\documentclass[conference]{IEEEtran}
\usepackage{times}

\usepackage[numbers,sort&compress]{natbib}
\usepackage{amsmath,amssymb,amsthm,bm}
\usepackage{graphicx,booktabs,xspace}
\usepackage{xcolor}
\usepackage{algorithm}
\usepackage{algpseudocode}
\usepackage{capt-of}
\usepackage{tikz}
\usetikzlibrary{arrows.meta,positioning,fit,backgrounds,calc}
\usepackage{pgfplots}\pgfplotsset{compat=1.17}\usepackage[bookmarks=true]{hyperref}
\hypersetup{pdftitle={Explicit Intelligence: Scaling Real-Time and Closed-Loop Code-as-Policies for Robot Deployments},pdfauthor={Jianfei Guo, Yufeng Jin, Weiran Liao, Qian Wang, Anrui Wang, Xiaogang Jia},pdfsubject={Robotics},pdfkeywords={explicit intelligence; code-as-policy; nested statecharts; parametric skills; digital twin; real2sim2real; closed-loop manipulation; long-horizon manipulation}}

\definecolor{eiSim}{RGB}{0,121,107}\definecolor{eiReal}{RGB}{204,85,0}\definecolor{eiCap}{RGB}{94,53,177}\definecolor{eiMon}{RGB}{21,101,192}\colorlet{eiInk}{black!85}
\colorlet{eiMute}{black!55}
\colorlet{eiRule}{black!45}
\tikzset{
  ei/.style={font=\sffamily\scriptsize,line cap=round,line join=round,text=eiInk,
    >={Stealth[length=3.2pt,width=2.6pt]}},
  ei card/.style={draw=eiRule,line width=0.4pt,rounded corners=2pt,fill=white},
  ei level/.style={draw=black!25,line width=0.35pt,rounded corners=1.5pt,fill=black!3},
  ei state/.style={draw=black!70,line width=0.45pt,rounded corners=3.2pt,fill=white,inner xsep=3pt,inner ysep=1.6pt,
    minimum height=0.3cm,font=\ttfamily\scriptsize},
  ei taught/.style={ei state,draw=eiCap,dash pattern=on 1.6pt off 1pt},
  ei edge/.style={->,line width=0.45pt,draw=black!70},
  ei taught edge/.style={->,line width=0.45pt,draw=eiCap,dash pattern=on 1.6pt off 1pt},
  ei pull/.style={line width=1.1pt,draw=eiInk},
  ei tag/.style={fill=eiInk,text=white,rounded corners=3.5pt,inner xsep=4pt,inner ysep=1.8pt,
    font=\sffamily\scriptsize\bfseries},
  ei badge sim/.style={fill=eiSim,text=white,rounded corners=1.5pt,inner xsep=3pt,inner ysep=1.6pt,
    font=\sffamily\scriptsize\bfseries},
  ei badge real/.style={fill=eiReal,text=white,rounded corners=1.5pt,inner xsep=3pt,inner ysep=1.6pt,
    font=\sffamily\scriptsize\bfseries},
  ei title/.style={font=\sffamily\footnotesize\bfseries,inner sep=0pt},
  ei note/.style={font=\sffamily\scriptsize,text=eiMute,inner sep=0pt},
  ei lbl/.style={font=\sffamily\scriptsize,inner sep=1pt},
}
 \newcommand{\ettotal}{580.62}
\newcommand{\etminutes}{9.7}
\newcommand{\etphases}{0.00/20.94/etOpen/open,20.94/315.92/etShelf/put plates on the shelf,315.92/559.68/etSeats/set the table,559.68/580.62/etClose/close}
\newcommand{\etphasecuts}{20.94,315.92,559.68}
\newcommand{\ettasks}{0.00/10.47/etOpen/,10.47/20.94/etOpen/,315.92/349.97/etSeats/plate,349.97/400.53/etSeats/fork,400.53/434.58/etSeats/knife,434.58/485.30/etSeats/plate,485.30/519.35/etSeats/fork,519.35/559.68/etSeats/knife,20.94/45.10/etShelf/plate,45.10/79.15/etShelf/plate,79.15/113.20/etShelf/plate,113.20/147.25/etShelf/plate,147.25/181.30/etShelf/plate,181.30/215.35/etShelf/plate,215.35/249.40/etShelf/plate,249.40/282.66/etShelf/plate,282.66/315.92/etShelf/plate,559.68/570.15/etClose/,570.15/580.62/etClose/}
\newcommand{\etbranches}{384.02/400.53/recover,461.86/468.66/yield,534.04/540.32/retry}
\expandafter\newcommand\csname etmomenta\endcsname{7.85}
\expandafter\newcommand\csname etmomentb\endcsname{18.32}
\expandafter\newcommand\csname etmomentc\endcsname{26.13}
\expandafter\newcommand\csname etmomentd\endcsname{42.63}
\expandafter\newcommand\csname etmomente\endcsname{516.88}
\expandafter\newcommand\csname etmomentf\endcsname{578.00}
\newcommand{\etopeneda}{315.92}
\newcommand{\etopenedb}{349.97}
\newcommand{\etopenedscale}{0.4655}
\newcommand{\etopenedrows}{4}
\newcommand{\etopenedblocks}{0.009/4.431/1/0/{navigate and look},4.441/15.850/1/0/{pick, navigate, place},0.009/4.245/2/0/{{\rmfamily\textsc{NavigateTo}(dishwasher)}},4.245/4.431/2/1/{},4.441/8.095/2/0/{{\rmfamily\textsc{PickOne}(plate$_i$)}},8.095/12.699/2/0/{{\rmfamily\textsc{NavigateTo}(table$_j$)}},12.699/15.850/2/0/{{\rmfamily\textsc{PlaceOne}(table$_j$, slot$_k$)}},4.450/4.627/3/1/{},4.627/6.023/3/0/{reach},6.023/8.095/3/0/{lift out},12.717/14.142/3/0/{carry},14.142/15.850/3/0/{set down},6.023/6.466/4/0/{},6.466/6.838/4/0/{},6.838/8.095/4/0/{extract},14.142/15.259/4/0/{insert},15.259/15.315/4/0/{},15.315/15.850/4/0/{}}
\newcommand{\etopenedled}{4.338/2/4.338/{look},4.539/3/4.916/{plan},6.245/4/6.245/{enter},6.652/4/6.877/{hold},15.287/4/14.616/{release},15.582/4/15.494/{retreat}}
\newcommand{\etcyclescale}{0.7067}
\newcommand{\etcycleblocks}{0.000/0.311/1/1/{},0.311/0.579/1/1/{},0.579/2.699/1/0/{reach},2.699/3.371/1/0/{enter},3.371/3.936/1/0/{hold},3.936/5.844/1/0/{extract},5.844/8.007/1/0/{carry},8.007/9.703/1/0/{insert},9.703/9.787/1/0/{},9.787/10.600/1/0/{retreat},10.600/10.911/1/1/{},10.911/11.179/1/1/{},10.600/11.179/1/1/{}}
\newcommand{\etcycleled}{0.155/1/0.226/{look},0.445/1/0.804/{plan},9.745/1/9.526/{release},10.890/1/10.914/{next look + plan}}
\newcommand{\etcyclenextreach}{11.179}
\expandafter\newcommand\csname etcyclemidlook\endcsname{0.155}
\expandafter\newcommand\csname etcyclemidplan\endcsname{0.445}
\expandafter\newcommand\csname etcyclemidreach\endcsname{1.639}
\expandafter\newcommand\csname etcyclemidenter\endcsname{3.035}
\expandafter\newcommand\csname etcyclemidhold\endcsname{3.653}
\expandafter\newcommand\csname etcyclemidextract\endcsname{4.890}
\expandafter\newcommand\csname etcyclemidcarry\endcsname{6.925}
\expandafter\newcommand\csname etcyclemidinsert\endcsname{8.855}
\expandafter\newcommand\csname etcyclemidrelease\endcsname{9.745}
\expandafter\newcommand\csname etcyclemidretreat\endcsname{10.194}
\newcommand{\etminutecm}{1.638}
 \definecolor{etOpen}{RGB}{226,208,170}\definecolor{etShelf}{RGB}{226,196,196}\definecolor{etSeats}{RGB}{180,208,188}\definecolor{etClose}{RGB}{204,204,198}\newcommand{\eiteaser}{\begin{tikzpicture}[ei,x=1cm,y=1cm]
\pgfmathsetmacro{\etscale}{15.85/\ettotal}
    \newcommand{\etx}[1]{2.05+\etscale*(##1)}
    \tikzset{
      img/.style={inner sep=0pt,anchor=south west},
      chip/.style={fill=white,fill opacity=0.9,text opacity=1,inner xsep=2.5pt,inner ysep=1.5pt,font=\sffamily\scriptsize,anchor=south west},
      et row/.style={anchor=base east,inner sep=0pt,text=eiMute},
      et in/.style={anchor=base,inner sep=0pt},
      et lead/.style={draw=black!60,line width=0.35pt},
      state/.style={draw=black!65,line width=0.35pt,fill=white},
      think/.style={draw=black!65,line width=0.35pt,fill=black!55},
    }
\newcommand{\etrows}[2]{\foreach \a/\b/\r/\k/\n in ##2 {
        \ifnum\k=1
          \draw[think] (2.05+\a,{##1-0.3*\r}) rectangle (2.05+\b,{##1-0.3*\r+0.3});
        \else
          \draw[state] (2.05+\a,{##1-0.3*\r}) rectangle (2.05+\b,{##1-0.3*\r+0.3});
          \node[et in] at ({2.05+(\a+\b)/2},{##1-0.3*\r+0.085}) {\n};
        \fi
      }}
\newcommand{\etledrow}[3]{\foreach \f/\r/\x/\n in ##2 {
        \draw[et lead] (2.05+\f,{##1-0.3*\r}) -- (2.05+\f,{##1-0.3*##3-0.05}) -- (2.05+\x,{##1-0.3*##3-0.14});
        \node[et in] at (2.05+\x,{##1-0.3*##3-0.36}) {\n};
      }}

\node[ei lbl,anchor=west] at (0,8.46) {\textbf{(a)} A scenario and its twin};
    \node[ei lbl,anchor=west] at (3.636,8.46) {\textbf{(b)} Continuous shelf pick-and-place. {\rmfamily\textsc{PickAndPlaceOne}$(\ell,b)$}: one pre-compiled program serves every lane $\ell$ and basket $b$};
    \node[img] at (0,7.29) {\includegraphics[width=3.556cm]{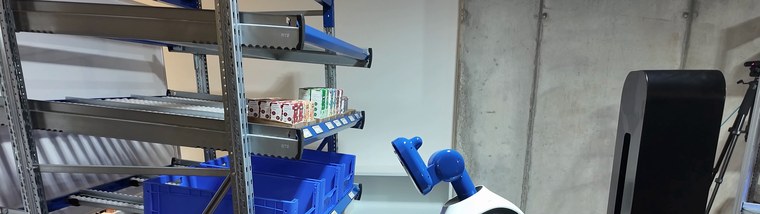}};
    \node[img] at (0,6.29) {\includegraphics[width=3.556cm]{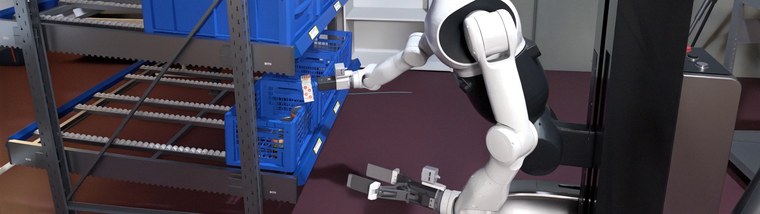}};
    \draw[white,line width=0.8pt] (0,7.29) -- (3.556,7.29);
    \node[ei badge real,anchor=north west] at (0.05,8.24) {Real};
    \node[ei badge sim,anchor=south west] at (0.05,6.34) {Twin};
    \foreach \tx/\file/\name in {3.636/teaser_run_reach/reach,7.272/teaser_run_hold/hold,10.908/teaser_run_carry/carry,14.544/teaser_run_insert/insert}{
      \node[img] at (\tx,6.29) {\includegraphics[width=3.556cm]{figures/img/\file}};
      \node[chip] at (\tx+0.05,6.34) {\name};
    }
    \node[ei badge real,anchor=north west] at (3.686,8.24) {Real robot};
\node[et row] at (1.90,5.705) {atomic skill};
    \etrows{5.92}{\etcycleblocks}
    \foreach \ax/\n in {5.414/reach,9.05/hold,12.686/carry,16.322/insert}{
      \draw[et lead] (\ax,6.29) -- (\ax,6.12) -- ({2.05+\csname etcyclemid\n\endcsname},6.12) -- ({2.05+\csname etcyclemid\n\endcsname},5.92);
    }
    \etledrow{5.92}{\etcycleled}{1}
    \node[anchor=base west,inner sep=0pt,text=eiMute] at (3.2,5.26) {both together \textless\,1\,s: the whole trip is planned before the arm moves};
\draw[state] ({2.05+\etcyclenextreach+0.68},5.92) -- ({2.05+\etcyclenextreach},5.92) -- ({2.05+\etcyclenextreach},5.62) -- ({2.05+\etcyclenextreach+0.68},5.62);
    \node[et in] at ({2.05+\etcyclenextreach+0.36},5.705) {reach};
    \draw[eiInk,line width=0.45pt] (2.05,5.12) -- ({2.05+\etcyclenextreach+0.68},5.12);
    \foreach \t in {0,5,10,15}{
      \draw[eiInk,line width=0.45pt] ({2.05+\etcyclescale*\t},5.12) -- ({2.05+\etcyclescale*\t},5.05);
      \node[anchor=base,inner sep=0pt] at ({2.05+\etcyclescale*\t},4.8) {\t};
    }
    \node[et row] at (1.90,4.8) {time (s)};
\pgfmathsetmacro{\etcallx}{2.05+\etcyclenextreach+0.84}
    \node[anchor=base west,inner sep=0pt,font=\sffamily\large\bfseries] (big) at (\etcallx,5.72) {240{\scriptsize/hour}};
    \node[ei lbl,anchor=west,inner sep=0pt] at ([xshift=3.5pt,yshift=7.6pt]big.base east) {\textbf{continuous real-world}};
    \node[ei lbl,anchor=west,inner sep=0pt] at ([xshift=3.5pt,yshift=-0.2pt]big.base east) {\textbf{pick-and-places}};
    \node[ei lbl,anchor=base west,inner sep=0pt] at (\etcallx,5.27) {15\,s each, with only \textless\,1\,s to};
    \node[ei lbl,anchor=base west,inner sep=0pt] at (\etcallx,4.97) {look and plan in between;};
    \node[ei lbl,anchor=base west,inner sep=0pt] at (\etcallx,4.67) {no LLM inference at deployment};

\node[ei lbl,anchor=west] at (0,4.28) {\textbf{(c)} An indoor scenario};
    \node[ei lbl,anchor=west] at (2.6,4.28) {\textbf{(d)} A long-horizon task in the twin: 19 subtasks, one statechart, 35 atomic skills reused; the dishwasher is emptied and the table set in \etminutes\,min};
    \begin{scope}[yshift=-0.55cm]
    \node[img] at (0,2.96) {\includegraphics[width=1.25cm]{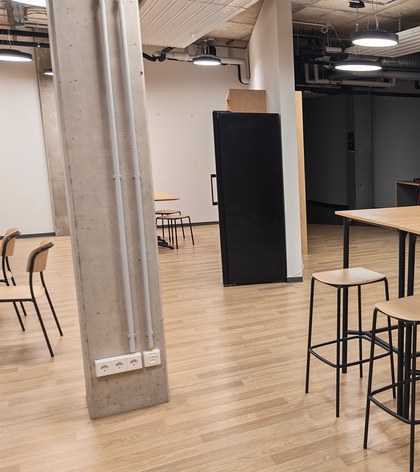}};
    \node[img] at (1.25,2.96) {\includegraphics[width=1.25cm]{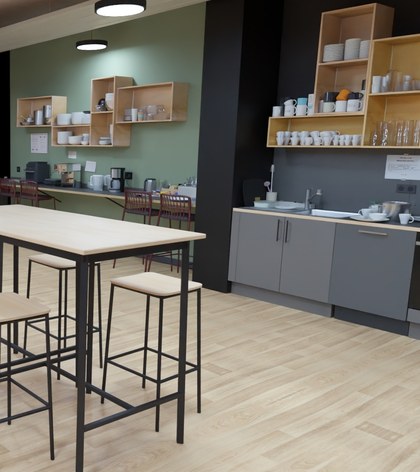}};
    \draw[white,line width=0.8pt] (1.25,2.96) -- (1.25,4.366);
    \node[ei badge real,anchor=north west] at (0.04,4.33) {Real};
    \node[ei badge sim,anchor=north east] at (2.46,4.33) {Twin};
\foreach \name/\title [count=\i] in {
      door/opening the dishwasher,
      rack/drawing out the rack,
      pick/picking a plate,
      shelf/placing it on the shelf,
      table/setting the table,
      close/closing the dishwasher}{
      \node[img] at (\i*2.6,2.96) {\includegraphics[width=2.5cm]{figures/img/teaser_kitchen_\name}};
      \node[anchor=base,inner sep=0pt] at (\i*2.6+1.25,4.45) {\title};
    }
    \node[ei badge sim,anchor=south west] at (2.64,3.0) {Simulation};
\foreach \m/\ax/\lv in {a/3.85/2.9,b/6.45/2.83,c/9.05/2.76,d/11.65/2.69,e/14.25/2.62,f/16.85/2.84}{
      \draw[et lead] (\ax,2.96) -- (\ax,\lv) -- ({\etx{\csname etmoment\m\endcsname}},\lv) -- ({\etx{\csname etmoment\m\endcsname}},2.54);
      \fill[black!60] ({\etx{\csname etmoment\m\endcsname}},2.54) circle[radius=0.9pt];
    }
\fill[black!9] ({\etx{\etopeneda}},1.86) -- (2.05,1.2) -- (17.9,1.2) -- ({\etx{\etopenedb}},1.86) -- cycle;
\node[et row] at (1.90,2.28) {stage};
    \foreach \a/\b/\c/\lab in \etphases {
      \fill[\c] ({\etx{\a}},2.22) rectangle ({\etx{\b}},2.54);
      \node[et in] at ({\etx{(\a+\b)/2}},2.28) {\lab};
    }
    \foreach \t in \etphasecuts {\draw[white,line width=0.6pt] ({\etx{\t}},2.22) -- ({\etx{\t}},2.54);}
\node[et row] at (1.90,1.92) {subtask};
    \foreach \a/\b/\c/\lab in \ettasks {
      \fill[\c!45] ({\etx{\a}},1.86) rectangle ({\etx{\b}},2.18);
      \draw[\c!60!black,line width=0.3pt] ({\etx{\a}},1.86) rectangle ({\etx{\b}},2.18);
      \node[et in] at ({\etx{(\a+\b)/2}},1.92) {\lab};
    }
    \draw[eiInk,line width=0.7pt] ({\etx{\etopeneda}},1.86) rectangle ({\etx{\etopenedb}},2.18);
\node[et row] at (1.90,1.56) {recovery branch};
    \foreach \a/\b/\lab in \etbranches {
      \fill[eiMon] ({\etx{\a}},1.5) rectangle ({\etx{\b}},1.82);
      \node[anchor=base west,inner sep=0pt,text=eiMon] at ({\etx{\b}+0.07},1.56) {\lab};
    }
    \draw[eiInk,line width=0.45pt] (2.05,1.63) -- (2.05,1.55) -- (2.05+\etminutecm,1.55) -- (2.05+\etminutecm,1.63);
    \node[anchor=base,inner sep=0pt] at ({2.05+\etminutecm/2},1.63) {1\,min};
\node[anchor=east,inner sep=0pt,text=eiMute,align=right] at (1.90,0.6) {inside one subtask:\\skills as calls\\with their goals,\\then their states};
    \etrows{1.2}{\etopenedblocks}
    \etledrow{1.2}{\etopenedled}{\etopenedrows}
    \draw[eiInk,line width=0.45pt] (2.05,-0.5) -- (17.9,-0.5);
    \foreach \t in {0,5,...,30}{
      \draw[eiInk,line width=0.45pt] ({2.05+\etopenedscale*\t},-0.5) -- ({2.05+\etopenedscale*\t},-0.57);
      \node[anchor=base,inner sep=0pt] at ({2.05+\etopenedscale*\t},-0.82) {\t};
    }
    \node[et row] at (1.90,-0.82) {time (s)};
    \end{scope}
  \end{tikzpicture}}
\newcommand{\eiteasercaption}{Explicit intelligence: we represent every task as one nested statechart of pre-compiled, parametric code-as-policies built from a shared atomic skill library, iterate it in a physics-aligned digital twin, and deploy it on the real robot as is. (a,\,c)~Two scenarios, each shown half in the real world and half in its twin. (b)~Continuous shelf pick-and-place on the real robot: 15\,s per pick-and-place, with only a pause of under 1\,s in between to look and plan (dark). (d)~Emptying a dishwasher and setting a table in the twin: stages, subtasks, and the recovery branches entered, with one subtask expanded level by level down to the atomic skills of~(b).}
 \makeatletter
\let\ei@maketitle\@maketitle
\renewcommand{\@maketitle}{\ei@maketitle
  \begin{center}\eiteaser\end{center}\vspace{-0.4em}\begin{minipage}{\textwidth}\captionof{figure}{\eiteasercaption}\label{fig:teaser}\end{minipage}\vspace{-0.4em}}
\makeatother

\begin{document}

\title{\huge Explicit Intelligence: Scaling Real-Time and Closed-Loop\\ Code-as-Policies for Robot Deployments}
\author{%
  \IEEEauthorblockN{Jianfei Guo, Yufeng Jin, Weiran Liao, Qian Wang, Anrui Wang, Xiaogang Jia}
  \IEEEauthorblockA{Chaser Robotics}}

\maketitle
\setcounter{figure}{1}

\begin{abstract}
Long-horizon manipulation faces a long tail of scenarios, objects, and exceptions.
Learned policies keep capability in network weights and pay for each new scenario and task with demonstrations and retraining; LLM coding agents that reason at run time pay on every execution.
We present explicit intelligence, which represents every robot task, from a single pick-and-place to a multi-hour workflow, as one nested statechart of interpretable programs: pre-compiled, parametric code-as-policies built from a shared atomic skill library.
Coding agents iterate the statechart offline in a real2sim2real proving ground, a structured, physics-aligned digital twin of the scenario that matches the real robot down to its command-to-joint chain.
We then deploy the statechart on the real robot as is.
Three properties build on one another.
Explicit intelligence is efficient and real-time: one pre-compiled skill plans the whole motion in real time for any goal in the goal domain, with no LLM inference when planning and acting.
It is closed-loop, and therefore robust and safe to deploy: an inner loop in every atomic skill tolerates state estimation error and refines the planned motion periodically; an outer-loop vision monitor reports deviations, and the statechart then enters recovery branches upon need, so the robot never acts outside its statechart.
It is scalable: for a new failure or a new task, we only need to teach it once, with a few photos or a sentence as guidance and 2--20 iterations in the twin.
Transferring a skill to a new scenario only requires changing a few parameters or lines of code, which we verify in a few iterations in the twin.
On a real mobile manipulator, one program picks and places continuously and fully autonomously at a shelf: 240 pick-and-places per hour, with a pause of under 1\,s between them to look and plan.
In a kitchen twin, a table-setting task of 19 subtasks executes as one statechart built from the same atomic skill library.
\end{abstract}

\section{Introduction}\label{sec:intro}

Robots that restock shelves, pack cartons, or empty a dishwasher face a long tail: each scenario has its own shelves and objects, and each task its own steps and exceptions.
Where a system keeps its capability decides where it pays for it.

Vision-language-action policies~\cite{zitkovich2023rt2,black2024pi0,nvidia2025gr00t} and world action models~\cite{kim2026cosmos} keep capability in network weights, so each new scenario or task requires fresh demonstrations, training, and validation (5 to 100 or more hours of robot data per task for $\pi_0$~\cite{black2024pi0}), a cost that multiplies across scenarios and tasks.

Large language models (LLMs) that plan or write code at run time~\cite{ichter2022saycan,liang2023code,fu2026capx,bagherieh2026agentic} keep capability in inference and pay on every execution: a humanoid's agent waits a median of 24.84\,s per model request~\cite{sensenova2026gpt6astra}.
Code written once by an agent and frozen removes that runtime cost~\cite{merler2026coding,sun2026reset,wei2026acecap}, so having no LLM inference in execution is not what sets our work apart; but such code stays tied to the scenarios where it was written~\cite{hu2026embodied,elmaaroufi2026rho}, dropping from 94.4\% on practice tasks to 47.7\% on perturbed ones~\cite{wang2026sear}.
What is missing is a skill that holds over a whole set of goals, a structure in which skills accumulate, and a place to prove both before the robot moves.

We propose \emph{explicit intelligence} (Fig.~\ref{fig:teaser}).
We represent every task as one nested statechart~\cite{harel1987statecharts}.
Each state of a long-horizon task expands into a skill, and each state of a skill expands into an atomic skill from a shared atomic skill library.
An atomic skill is an interpretable program, written as a parametric code-as-policy.
Coding agents iterate the statechart offline in a real2sim2real proving ground~\cite{torne2024reconciling}, which is a structured, physics-aligned digital twin of the scenario.
We call this process agentic recursive self-improvement (RSI)~\cite{schmidhuber2003godel} with human in the loop: a person guides the agent with a few photos, a sentence, or a guidebook, and never with teleoperated demonstrations.
We then deploy the statechart on the real robot as is (Fig.~\ref{fig:architecture}).

Three properties follow, in this order: \emph{real-time} execution sets the framework, \emph{closed-loop} control holds it steady on the real robot, and a \emph{scalable} design carries both to new tasks and scenarios.
Our contributions are
(1)~a nested statechart in which long-horizon tasks, skills, failure recovery branches, and learned skills share one node contract and one atomic skill library (Sec.~\ref{sec:explicit});
(2)~pre-compiled parametric skills with task-goal generalization: one program plans the whole motion at once for any goal in the goal domain we specify for it, with no LLM inference when planning and acting (Sec.~\ref{sec:real-time});
(3)~an inner loop inside every atomic skill that tolerates state estimation error and corrects for it during execution, and an outer loop that reports deviations so that the statechart enters a recovery branch, which together make the system robust and safe to deploy (Sec.~\ref{sec:closed-loop});
(4)~teaching once, with a few photos or a sentence as guidance and 2--20 iterations in the twin, and transfer to new scenarios and end effectors by local edits, at a cost that we measure in changed lines of code, tokens, and iterations (Sec.~\ref{sec:scalable}); and
(5)~a real2sim2real proving ground that reproduces the robot's command-to-joint chain stage by stage (Sec.~\ref{sec:twin}).
On a real mobile manipulator, one program picks and places continuously at 240 pick-and-places per hour, with a pause of under 1\,s in between to look and plan; in a kitchen twin, a table-setting task of 19 subtasks is built from the same library (Sec.~\ref{sec:eval}).
 \section{Explicit Intelligence}\label{sec:explicit}

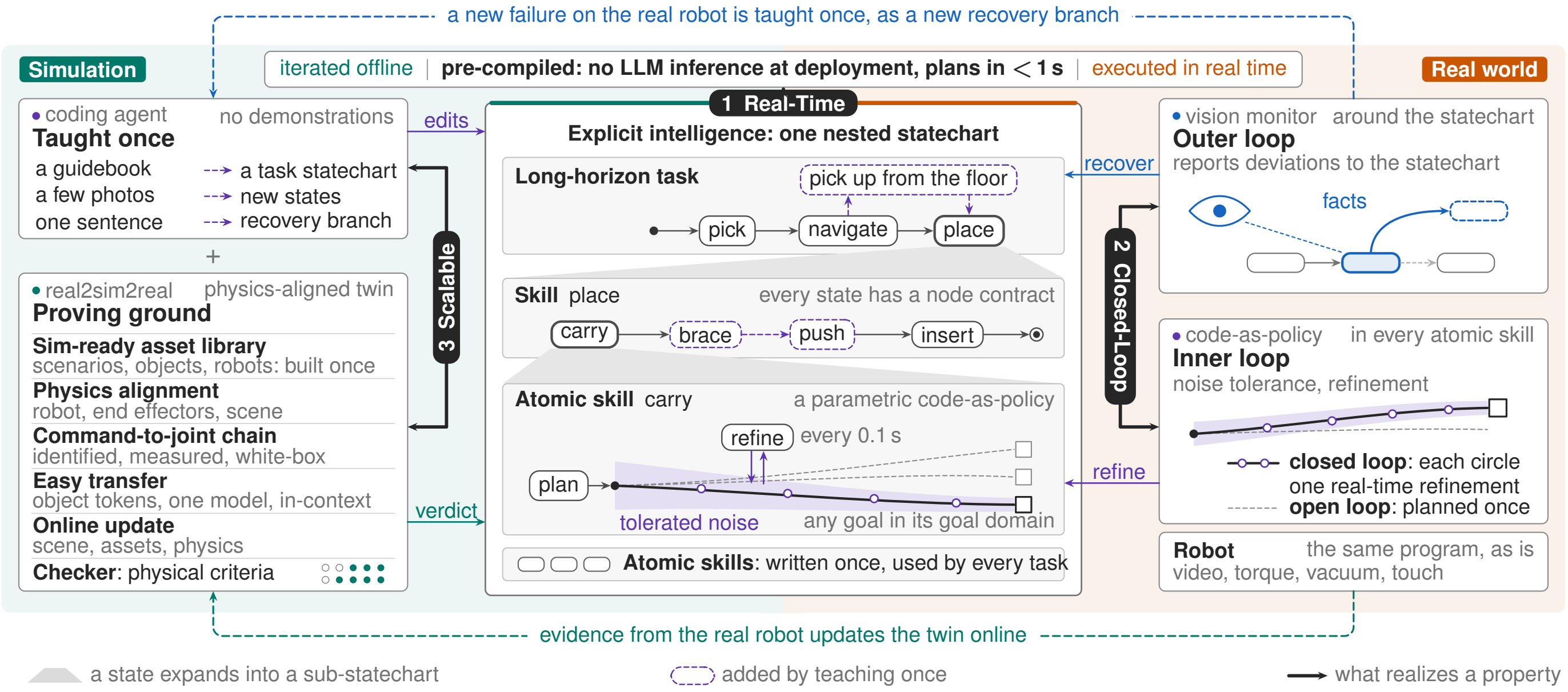
\begin{figure*}[t]
  \centering
  \begin{tikzpicture}[ei,x=1cm,y=1cm]
    \tikzset{st/.style={ei state,font=\sffamily\scriptsize},tst/.style={ei taught,font=\sffamily\scriptsize}}
\fill[eiSim!7,rounded corners=3pt] (0,0.05) rectangle (9.2,6.62);
    \fill[eiReal!8,rounded corners=3pt] (8.9,0.05) rectangle (18.1,6.62);
    \fill[eiSim!7] (8.8,0.05) rectangle (9.05,6.62);
    \fill[eiReal!8] (9.05,0.05) rectangle (9.3,6.62);
    \node[ei badge sim,anchor=west] at (0.2,6.34) {Simulation};
    \node[ei badge real,anchor=east] at (17.9,6.34) {Real world};

\node[ei card,inner xsep=5pt,inner ysep=2.4pt,font=\sffamily\scriptsize] (plate) at (9.05,6.34)
      {\textcolor{eiSim}{iterated offline}\enspace\textcolor{eiRule}{\textbar}\enspace\textbf{pre-compiled: no LLM inference at deployment, plans in \textless\,1\,s}\enspace\textcolor{eiRule}{\textbar}\enspace\textcolor{eiReal}{executed in real time}};

\draw[ei card,draw=black!55,line width=0.5pt] (5.6,0.25) rectangle (12.5,5.95);
    \draw[eiSim,line width=1.4pt] (5.67,5.95) -- (9.05,5.95);
    \draw[eiReal,line width=1.4pt] (9.05,5.95) -- (12.43,5.95);
    \node[ei tag] (t1) at (9.05,5.95) {1\enspace Real-Time};
    \draw[ei pull,->] (t1.north) -- (plate.south);
    \node[font=\sffamily\scriptsize\bfseries,inner sep=0pt] at (9.05,5.58) {Explicit intelligence: one nested statechart};

\draw[ei level] (5.8,4.2) rectangle (12.3,5.32);
    \node[ei lbl,anchor=west] at (5.9,5.08) {\textbf{Long-horizon task}};
    \fill[black!80] (7.55,4.47) circle (0.05);
    \node[st] (pick) at (8.4,4.47) {pick};
    \node[st] (drive) at (9.8,4.47) {navigate};
    \node[st,line width=0.8pt] (place) at (11.2,4.47) {place};
    \draw[ei edge] (7.6,4.47) -- (pick);
    \draw[ei edge] (pick) -- (drive);
    \draw[ei edge] (drive) -- (place);
    \node[tst] (floor) at (10.5,5.06) {pick up from the floor};
    \draw[ei taught edge] (drive.north) -- (drive.north |- floor.south);
    \draw[ei taught edge] (place.north |- floor.south) -- (place.north);

\fill[black!10] (place.south west) -- (5.8,3.92) -- (12.3,3.92) -- (place.south east) -- cycle;
    \draw[ei level] (5.8,3.0) rectangle (12.3,3.92);
    \node[ei lbl,anchor=west] at (5.9,3.71) {\textbf{Skill}\enspace place};
    \node[ei note,anchor=east] at (12.2,3.71) {every state has a node contract};
    \node[st,line width=0.8pt] (carry) at (6.75,3.27) {carry};
    \node[tst] (brace) at (8.15,3.27) {brace};
    \node[tst] (push) at (9.5,3.27) {push};
    \node[st] (insert) at (10.95,3.27) {insert};
    \draw[line width=0.45pt,black!70] (11.98,3.27) circle (0.075);
    \fill[black!80] (11.98,3.27) circle (0.04);
    \draw[ei edge] (carry) -- (brace);
    \draw[ei taught edge] (brace) -- (push);
    \draw[ei edge] (push) -- (insert);
    \draw[ei edge] (insert) -- (11.9,3.27);

\fill[black!10] (carry.south west) -- (5.8,2.7) -- (12.3,2.7) -- (carry.south east) -- cycle;
    \draw[ei level] (5.8,0.95) rectangle (12.3,2.7);
    \node[ei lbl,anchor=west] at (5.9,2.5) {\textbf{Atomic skill}\enspace carry};
    \node[ei note,anchor=east] at (12.2,2.5) {a parametric code-as-policy};
    \node[st] (plan) at (6.45,1.52) {plan};
    \node[st] (refine) at (8.75,2.08) {refine};
    \node[ei note,anchor=west] at ([xshift=2pt]refine.east) {every 0.1\,s};
\fill[eiCap!16] (7.1,1.8) .. controls (8.6,1.63) and (10.2,1.4) .. (11.72,1.38)
      -- (11.72,1.22) .. controls (10.2,1.2) and (8.6,1.28) .. (7.1,1.24) -- cycle;
    \draw[black!45,line width=0.4pt,dash pattern=on 1.4pt off 1pt] (7.1,1.52) .. controls (9.0,1.58) and (10.6,1.83) .. (11.72,1.94);
    \draw[black!45,line width=0.4pt,dash pattern=on 1.4pt off 1pt] (7.1,1.52) .. controls (9.0,1.56) and (10.6,1.68) .. (11.72,1.62);
    \draw[line width=0.8pt,eiInk] (7.1,1.52) .. controls (8.6,1.46) and (10.2,1.31) .. (11.72,1.3);
    \fill[eiInk] (7.1,1.52) circle (0.05);
    \foreach \px/\py in {8.1/1.485,9.1/1.43,10.1/1.37,11.05/1.32}{\draw[eiCap,fill=white,line width=0.5pt] (\px,\py) circle (0.045);}
    \foreach \ty in {1.94,1.62}{\draw[black!45,fill=white,line width=0.4pt] (11.74,\ty-0.09) rectangle (11.92,\ty+0.09);}
    \draw[eiInk,fill=white,line width=0.6pt] (11.74,1.21) rectangle (11.92,1.39);
    \draw[ei edge] (plan) -- (7.05,1.52);
    \draw[->,eiCap,line width=0.5pt] ([xshift=-2pt]refine.south) -- ++(0,-0.38);
    \draw[<-,eiCap,line width=0.5pt] ([xshift=2pt]refine.south) -- ++(0,-0.38);
    \node[ei note,anchor=west,text=eiCap] at (7.15,1.1) {tolerated noise};
    \node[ei note,anchor=east] at (12.2,1.1) {any goal in its goal domain};

\draw[ei level] (5.8,0.42) rectangle (12.3,0.8);
    \foreach \cx in {5.98,6.36,6.74}{\draw[black!60,line width=0.4pt,rounded corners=1.8pt,fill=white] (\cx,0.53) rectangle +(0.3,0.16);}
    \node[ei lbl,anchor=west] at (7.15,0.61) {\textbf{Atomic skills}: written once, used by every task};

\draw[ei card] (0.2,4.38) rectangle (4.7,6.0);
    \fill[eiCap] (0.4,5.8) circle (0.045);
    \node[ei note,anchor=west] at (0.5,5.8) {coding agent};
    \node[ei note,anchor=east] at (4.55,5.8) {no demonstrations};
    \node[ei title,anchor=west] at (0.35,5.52) {Taught once};
    \foreach \ry/\src/\dst in {5.17/a guidebook/a task statechart,4.87/a few photos/new states,4.57/one sentence/recovery branch}{
      \node[ei lbl,anchor=west] at (0.35,\ry) {\src};
      \draw[ei taught edge] (2.35,\ry) -- (2.67,\ry);
      \node[ei lbl,anchor=west] at (2.72,\ry) {\dst};
    }
    \node[font=\sffamily\small,text=eiMute,inner sep=0pt] at (2.45,4.18) {+};

    \draw[ei card] (0.2,0.3) rectangle (4.7,3.98);
    \fill[eiSim] (0.4,3.78) circle (0.045);
    \node[ei note,anchor=west] at (0.5,3.78) {real2sim2real};
    \node[ei note,anchor=east] at (4.55,3.78) {physics-aligned twin};
    \node[ei title,anchor=west] at (0.35,3.5) {Proving ground};
    \foreach \ry/\name/\detail in {
      3.02/Sim-ready asset library/{scenarios, objects, robots: built once},
      2.5/Physics alignment/{robot, end effectors, scene},
      1.98/Command-to-joint chain/{identified, measured, white-box},
      1.46/Easy transfer/{object tokens, one model, in-context},
      0.94/Online update/{scene, assets, physics}}{
      \draw[black!18,line width=0.3pt] (0.35,\ry+0.26) -- (4.55,\ry+0.26);
      \node[ei lbl,anchor=west] at (0.32,\ry+0.1) {\textbf{\name}};
      \node[ei note,anchor=west] at (0.35,\ry-0.13) {\detail};
    }
\draw[black!18,line width=0.3pt] (0.35,0.68) -- (4.55,0.68);
    \node[ei lbl,anchor=west] at (0.32,0.5) {\textbf{Checker}: physical criteria};
    \foreach \vx [count=\vi] in {3.75,3.91,4.07,4.23,4.39}{
      \foreach \vy [count=\vj] in {0.57,0.43}{
        \pgfmathtruncatemacro{\pass}{(\vi+\vj>3)}
        \ifnum\pass=1 \fill[eiSim] (\vx,\vy) circle (0.04);\else \draw[black!45,line width=0.3pt] (\vx,\vy) circle (0.04);\fi
      }
    }

\draw[ei pull,<->] (4.7,5.2) -- (5.15,5.2) -- (5.15,2.2) -- (4.7,2.2);
    \node[ei tag,rotate=90] at (5.15,3.7) {3\enspace Scalable};
    \draw[->,eiCap,line width=0.5pt] (4.7,5.62) -- node[ei lbl,above,text=eiCap] {edits} (5.6,5.62);
    \draw[->,eiSim,line width=0.5pt] (4.7,1.1) -- node[ei lbl,above,text=eiSim] {verdict} (5.6,1.1);

\draw[ei card] (13.4,3.75) rectangle (17.9,6.0);
    \fill[eiMon] (13.6,5.8) circle (0.045);
    \node[ei note,anchor=west] at (13.7,5.8) {vision monitor};
    \node[ei note,anchor=east] at (17.75,5.8) {around the statechart};
    \node[ei title,anchor=west] at (13.55,5.52) {Outer loop};
    \node[ei note,anchor=west] at (13.55,5.24) {reports deviations to the statechart};
\draw[eiMon,line width=0.6pt] (13.75,4.7) .. controls (13.95,4.93) and (14.25,4.93) .. (14.45,4.7) .. controls (14.25,4.47) and (13.95,4.47) .. cycle;
    \fill[eiMon] (14.1,4.7) circle (0.075);
    \foreach \nx/\nn in {14.75/a,15.85/b,16.95/c}{\node[draw=black!55,line width=0.4pt,rounded corners=2.6pt,fill=white,minimum width=0.66cm,minimum height=0.22cm,inner sep=0pt] (o\nn) at (\nx,4.1) {};}
    \node[draw=eiMon,line width=0.8pt,rounded corners=2.6pt,fill=eiMon!12,minimum width=0.66cm,minimum height=0.22cm,inner sep=0pt] (ob) at (15.85,4.1) {};
    \node[draw=eiMon,line width=0.6pt,rounded corners=2.6pt,fill=white,minimum width=0.66cm,minimum height=0.22cm,inner sep=0pt,dash pattern=on 1.6pt off 1pt] (od) at (17.1,4.7) {};
    \draw[ei edge,draw=black!55] (oa) -- (ob);
    \draw[ei edge,draw=black!30,dash pattern=on 1pt off 1pt] (ob) -- (oc);
    \draw[->,eiMon,line width=0.7pt] (ob.north) to[out=85,in=180] (od.west);
    \draw[eiMon,line width=0.4pt,dash pattern=on 1pt off 1pt] (14.4,4.57) -- (ob.north west);
    \node[ei note,anchor=south,text=eiMon] at (15.55,4.72) {facts};

    \draw[ei card] (13.4,1.08) rectangle (17.9,3.45);
    \fill[eiCap] (13.6,3.25) circle (0.045);
    \node[ei note,anchor=west] at (13.7,3.25) {code-as-policy};
    \node[ei note,anchor=east] at (17.75,3.25) {in every atomic skill};
    \node[ei title,anchor=west] at (13.55,2.97) {Inner loop};
    \node[ei note,anchor=west] at (13.55,2.69) {noise tolerance, refinement};
\fill[eiCap!16] (13.8,2.26) .. controls (14.9,2.32) and (16.0,2.5) .. (17.2,2.5)
      -- (17.2,2.34) .. controls (16.0,2.3) and (14.9,2.1) .. (13.8,1.98) -- cycle;
    \draw[black!45,line width=0.4pt,dash pattern=on 1.4pt off 1pt] (13.8,2.12) .. controls (15.0,2.15) and (16.2,2.19) .. (17.2,2.17);
    \draw[line width=0.8pt,eiInk] (13.8,2.12) .. controls (14.9,2.19) and (16.0,2.4) .. (17.2,2.42);
    \fill[eiInk] (13.8,2.12) circle (0.05);
    \foreach \px/\py in {14.65/2.19,15.4/2.27,16.1/2.35,16.75/2.4}{\draw[eiCap,fill=white,line width=0.5pt] (\px,\py) circle (0.045);}
    \draw[eiInk,fill=white,line width=0.6pt] (17.22,2.32) rectangle (17.42,2.52);
\draw[line width=0.8pt,eiInk] (14.2,1.78) -- (14.78,1.78);
    \foreach \px in {14.36,14.62}{\draw[eiCap,fill=white,line width=0.5pt] (\px,1.78) circle (0.045);}
    \node[ei lbl,anchor=west,inner sep=0pt] at (14.9,1.78) {\textbf{closed loop}: each circle};
    \node[ei lbl,anchor=west,inner sep=0pt] at (14.9,1.52) {one real-time refinement};
    \draw[black!45,line width=0.4pt,dash pattern=on 1.4pt off 1pt] (14.2,1.26) -- (14.78,1.26);
    \node[ei lbl,anchor=west,inner sep=0pt] at (14.9,1.26) {\textbf{open loop}: planned once};

    \draw[ei card] (13.4,0.3) rectangle (17.9,0.98);
    \node[ei lbl,anchor=west] at (13.52,0.77) {\textbf{Robot}};
    \node[ei note,anchor=east] at (17.75,0.77) {the same program, as is};
    \node[ei note,anchor=west] at (13.55,0.5) {video, torque, vacuum, touch};

\draw[ei pull,<->] (13.4,4.75) -- (12.95,4.75) -- (12.95,2.2) -- (13.4,2.2);
    \node[ei tag,rotate=-90] at (12.95,3.48) {2\enspace Closed-Loop};
    \draw[->,eiMon,line width=0.5pt] (13.4,5.12) -- node[ei lbl,above,text=eiMon,pos=0.42] {recover} (12.3,5.12);
    \draw[->,eiCap,line width=0.5pt] (13.4,1.55) -- node[ei lbl,above,text=eiCap,pos=0.42] {refine} (12.3,1.55);

\draw[eiMon,line width=0.6pt,dash pattern=on 2.4pt off 1.4pt,->,rounded corners=3pt] (15.65,6.0) -- (15.65,6.95) -- (2.45,6.95) -- (2.45,6.0);
    \node[ei lbl,fill=white,inner xsep=4pt,text=eiMon] at (9.05,6.95) {a new failure on the real robot is taught once, as a new recovery branch};
    \draw[eiSim,line width=0.6pt,dash pattern=on 2.4pt off 1.4pt,->,rounded corners=3pt] (15.65,0.3) -- (15.65,-0.22) -- (2.45,-0.22) -- (2.45,0.3);
    \node[ei lbl,fill=white,inner xsep=4pt,text=eiSim] at (9.05,-0.22) {evidence from the real robot updates the twin online};

\begin{scope}[yshift=-0.68cm]
      \fill[black!14] (0.3,-0.08) -- (0.5,0.09) -- (0.74,0.09) -- (0.94,-0.08) -- cycle;
      \node[ei note,anchor=west] at (1.02,0) {a state expands into a sub-statechart};
      \node[ei taught,minimum width=0.5cm,minimum height=0.2cm,inner sep=0pt] at (8.0,0) {};
      \node[ei note,anchor=west] at (8.33,0) {added by teaching once};
      \draw[ei pull,->] (14.9,0) -- (15.35,0);
      \node[ei note,anchor=west] at (15.43,0) {what realizes a property};
    \end{scope}
  \end{tikzpicture}
  \caption{Explicit intelligence at a glance. Every task is one nested statechart whose states expand into skills and atomic skills, each a parametric code-as-policy. A coding agent iterates it offline in the real2sim2real proving ground, and we deploy it on the real robot as is; the numbered tags mark what realizes each property.}
  \label{fig:architecture}\vspace{-0.8em}
\end{figure*}
 
\noindent\textbf{Overview.}
In explicit intelligence, the robot's policy is a nested statechart of interpretable programs, and we develop it in a digital twin of the scenario (Fig.~\ref{fig:architecture}).
The statechart, the programs, and the twin are all explicit: people and coding agents can inspect, edit, and verify each of them.
The whole pipeline starts from the scenario, not from demonstrations.
We first replicate the scenario into a structured, physics-aligned digital twin (Sec.~\ref{sec:twin}).
A coding agent then writes the statechart and its skills, guided by a person who provides a guidebook, a few photos, or a sentence.
The agent iterates them in the twin until they pass a checker for all goals and under noise, and the person then approves the result (Sec.~\ref{sec:scalable}).
We then deploy the approved program on the real robot as is.
We update the twin with recordings from the real robot, and when the robot encounters a failure that no recovery branch covers yet, we only need to teach it once: the fix is added as a new recovery branch.

\noindent\textbf{Nested statechart.}\label{sec:statechart}
We use the same representation for long-horizon tasks, skills, and atomic skills: a nested statechart~\cite{harel1987statecharts}, which is a state machine whose states can themselves contain statecharts.
We give every state a node contract~\cite{meyer1992applying} that specifies its inputs, when it may be entered, what must remain true while it is active, when it is complete, and which outcomes it can have.
Any node that satisfies the contract can be used for the state: a code-as-policy, a sub-statechart, or a learned skill.
A transition is triggered by the outcome of a node or by a fact about the world, which is true, false, or unknown~\cite{kleene1952introduction}.
We do not use hard-coded timeouts: while a fact is unknown, the statechart waits for more evidence instead of guessing.

We handle failures inside the same statechart.
Each known failure has a failure recovery branch: a group of states that retries a step, recovers a dropped object, yields to a person, asks a person for help, or hands over control.
A recovery branch is added alongside the main path and does not change it, similar to a fallback in a behavior tree~\cite{iovino2022survey}.
Failures are extra branches, not surprises.

All tasks are built from one shared atomic skill library, so when we improve one atomic skill, every task that uses it improves as well.
Larger tasks are built by nesting: a long-horizon task such as table setting is specified as a list of subtasks and loaded as one statechart, including its recovery branches (Fig.~\ref{fig:teaser}d, Sec.~\ref{sec:exp-case}).
At run time, an interpreter executes one step of the statechart in a median of 0.16\,ms.
 \section{The Real2Sim2Real Proving Ground}\label{sec:twin}

\newcommand{\eivacuumreal}{(0.0,0.0) (0.1,0.0) (0.2,0.0) (0.3,0.0) (0.4,0.0) (0.5,0.0) (0.6,0.0) (0.7,0.0) (0.8,0.0) (0.9,0.0) (1.0,0.0) (1.1,1.0) (1.2,2.0) (1.3,3.0) (1.4,12.0) (1.5,29.0) (1.6,40.0) (1.7,48.0) (1.8,51.0) (1.9,53.0) (2.0,54.0) (2.1,55.0) (2.2,55.0) (2.3,54.0) (2.4,55.0) (2.5,56.0) (2.6,55.0) (2.7,55.0) (2.8,56.0) (2.9,54.0) (3.0,55.0) (3.1,55.0) (3.2,56.0) (3.3,57.0) (3.4,56.0) (3.5,55.0) (3.6,56.0) (3.7,57.0) (3.8,56.0) (3.9,56.0) (4.0,57.0) (4.1,56.0) (4.2,56.0) (4.3,57.0) (4.4,56.0) (4.5,57.0) (4.6,57.0) (4.7,56.0) (4.8,57.0) (4.9,57.0) (5.0,56.0) (5.1,57.0) (5.2,56.0) (5.3,57.0) (5.4,56.0) (5.5,57.0) (5.6,57.0) (5.7,56.0) (5.8,57.0) (5.9,57.0) (6.0,56.0) (6.1,58.0) (6.2,58.0) (6.3,58.0) (6.4,58.0) (6.5,58.0) (6.6,57.0) (6.7,57.0) (6.8,57.0) (6.9,57.0) (7.0,57.0) (7.1,57.0) (7.2,57.0) (7.3,57.0) (7.4,57.0) (7.5,57.0) (7.6,57.0) (7.7,57.0) (7.8,57.0) (7.9,57.0) (8.0,57.0) (8.1,57.0) (8.2,57.0) (8.3,57.0) (8.4,57.0) (8.5,57.0) (8.6,57.0) (8.7,57.0) (8.8,57.0) (8.9,57.0) (9.0,57.0) (9.1,57.0) (9.2,58.0) (9.3,58.0) (9.4,58.0) (9.5,58.0) (9.6,58.0) (9.7,58.0) (9.8,57.0) (9.9,58.0) (10.0,57.0) (10.1,58.0) (10.2,57.0) (10.3,57.0) (10.4,57.0) (10.5,58.0) (10.6,57.0) (10.7,58.0) (10.8,57.0) (10.9,58.0) (11.0,57.0) (11.1,58.0) (11.2,58.0) (11.3,58.0) (11.4,58.0) (11.5,58.0) (11.6,58.0) (11.7,58.0) (11.8,58.0) (11.9,58.0) (12.0,57.0) (12.1,58.0) (12.2,58.0) (12.3,58.0) (12.4,58.0) (12.5,58.0) (12.6,58.0) (12.7,58.0) (12.8,58.0) (12.9,58.0) (13.0,58.0) (13.1,58.0) (13.2,58.0) (13.3,58.0) (13.4,58.0) (13.5,58.0) (13.6,58.0) (13.7,58.0) (13.8,58.0) (13.9,58.0) (14.0,58.0) (14.1,58.0) (14.2,58.0) (14.3,58.0) (14.4,58.0) (14.5,58.0) (14.6,58.0) (14.7,58.0) (14.8,58.0) (14.9,58.0) (15.0,58.0) (15.1,58.0) (15.2,58.0) (15.3,58.0) (15.4,58.0) (15.5,58.0) (15.6,58.0) (15.7,58.0) (15.8,58.0) (15.9,58.0) (16.0,58.0) (16.1,58.0) (16.2,58.0) (16.3,58.0) (16.4,58.0) (16.5,58.0) (16.6,58.0) (16.7,58.0) (16.8,58.0) (16.9,58.0) (17.0,58.0) (17.1,58.0) (17.2,58.0) (17.3,58.0) (17.4,58.0) (17.5,58.0) (17.6,58.0) (17.7,58.0) (17.8,58.0) (17.9,58.0) (18.0,0.0) (18.1,0.0) (18.2,0.0) (18.3,0.0) (18.4,0.0) (18.5,0.0) (18.6,0.0) (18.7,0.0) (18.8,0.0) (18.9,0.0) (19.0,0.0) (19.1,0.0) (19.2,0.0) (19.3,0.0) (19.4,0.0) (19.5,0.0) (19.6,0.0) (19.7,0.0) (19.8,0.0) (19.9,0.0)}
\newcommand{\eivacuumtwin}{(0.0,0.0) (0.1,0.0) (0.2,0.0) (0.3,0.0) (0.4,0.0) (0.5,0.0) (0.6,0.0) (0.7,0.0) (0.8,0.0) (0.9,0.0) (1.0,7.4) (1.1,14.7) (1.2,21.5) (1.3,36.2) (1.4,48.0) (1.5,54.0) (1.6,53.0) (1.7,54.2) (1.8,55.3) (1.9,56.0) (2.0,56.3) (2.1,56.5) (2.2,56.6) (2.3,56.7) (2.4,56.7) (2.5,56.7) (2.6,56.7) (2.7,56.7) (2.8,56.8) (2.9,56.8) (3.0,56.8) (3.1,56.8) (3.2,56.8) (3.3,56.8) (3.4,56.8) (3.5,56.8) (3.6,56.8) (3.7,56.8) (3.8,56.8) (3.9,56.8) (4.0,56.8) (4.1,56.8) (4.2,56.8) (4.3,56.8) (4.4,56.8) (4.5,56.8) (4.6,56.8) (4.7,56.8) (4.8,56.8) (4.9,56.8) (5.0,56.8) (5.1,56.8) (5.2,56.8) (5.3,56.8) (5.4,56.8) (5.5,56.8) (5.6,56.8) (5.7,56.8) (5.8,56.8) (5.9,56.8) (6.0,56.8) (6.1,56.8) (6.2,56.8) (6.3,56.8) (6.4,56.8) (6.5,56.8) (6.6,56.8) (6.7,56.8) (6.8,56.8) (6.9,56.8) (7.0,56.8) (7.1,56.8) (7.2,56.8) (7.3,56.8) (7.4,56.8) (7.5,56.8) (7.6,56.8) (7.7,56.8) (7.8,56.8) (7.9,56.8) (8.0,56.8) (8.1,56.8) (8.2,56.8) (8.3,56.8) (8.4,56.8) (8.5,56.8) (8.6,56.8) (8.7,56.8) (8.8,56.8) (8.9,56.8) (9.0,56.8) (9.1,56.8) (9.2,56.8) (9.3,56.8) (9.4,56.8) (9.5,56.8) (9.6,56.8) (9.7,56.8) (9.8,56.8) (9.9,56.8) (10.0,56.8) (10.1,56.8) (10.2,56.8) (10.3,56.8) (10.4,56.8) (10.5,56.8) (10.6,56.8) (10.7,56.8) (10.8,56.8) (10.9,56.8) (11.0,56.8) (11.1,56.8) (11.2,56.8) (11.3,56.8) (11.4,56.8) (11.5,56.8) (11.6,56.8) (11.7,56.8) (11.8,56.8) (11.9,56.8) (12.0,56.8) (12.1,56.8) (12.2,56.8) (12.3,56.8) (12.4,56.8) (12.5,56.8) (12.6,56.8) (12.7,56.8) (12.8,56.8) (12.9,56.8) (13.0,56.8) (13.1,56.8) (13.2,56.8) (13.3,56.8) (13.4,56.8) (13.5,56.8) (13.6,56.8) (13.7,56.8) (13.8,56.8) (13.9,56.8) (14.0,56.8) (14.1,56.8) (14.2,56.8) (14.3,56.8) (14.4,56.8) (14.5,56.8) (14.6,56.8) (14.7,56.8) (14.8,56.8) (14.9,56.8) (15.0,56.8) (15.1,56.8) (15.2,56.8) (15.3,56.8) (15.4,56.8) (15.5,56.8) (15.6,56.8) (15.7,56.8) (15.8,56.8) (15.9,56.8) (16.0,56.8) (16.1,56.8) (16.2,56.8) (16.3,56.8) (16.4,56.8) (16.5,56.5) (16.6,56.0) (16.7,57.0) (16.8,58.0) (16.9,58.8) (17.0,58.0) (17.1,57.5) (17.2,57.2) (17.3,57.0) (17.4,56.9) (17.5,56.8) (17.6,56.8) (17.7,56.8) (17.8,56.8) (17.9,57.1) (18.0,0.0) (18.1,0.0) (18.2,0.0) (18.3,0.0) (18.4,0.0) (18.5,0.0) (18.6,0.0) (18.7,0.0) (18.8,0.0) (18.9,0.0) (19.0,0.0) (19.1,0.0) (19.2,0.0) (19.3,0.0) (19.4,0.0) (19.5,0.0) (19.6,0.0) (19.7,0.0) (19.8,0.0) (19.9,0.0)}
 \begin{figure*}[t]
  \centering
  \begin{tikzpicture}[ei,x=1cm,y=1cm]
    \tikzset{
      img/.style={inner sep=0pt,anchor=south west},
      eimark/.style={circle,fill=white,draw=eiInk,line width=0.4pt,inner sep=0.6pt,font=\sffamily\scriptsize\bfseries,minimum size=0.27cm},
      read/.style={ei lbl,anchor=west,inner sep=0pt},
    }
\newcommand{\eitree}[4]{\pgfmathsetmacro{\ty}{1.8-0.255*#2}\pgfmathsetmacro{\tx}{#1+0.2*#3}\ifnum#3>0 \draw[black!45,line width=0.35pt] (\tx-0.13,\ty+0.15) -- (\tx-0.13,\ty) -- (\tx-0.03,\ty);\fi
      \node[ei lbl,anchor=west] at (\tx,\ty) {#4};}
\newcommand{\eipair}[5]{\node[img] at (#1,0) {\includegraphics[width=2.5cm,height=2.15cm]{figures/img/align_#2_real}};
      \node[img] at (#1+2.56,0) {\includegraphics[width=2.5cm,height=2.15cm]{figures/img/align_#2_twin}};
      \node[ei badge real,anchor=north west] at (#1+0.05,2.1) {Real};
      \node[ei badge sim,anchor=north west] at (#1+2.61,2.1) {Twin};
      \node[img] at (#1+5.26,0) {\includegraphics[width=1.15cm,height=2.15cm]{figures/img/align_#2_part}};
      \begin{scope}
        \clip (#1+7.6,1.075) circle[radius=1.075cm];
        \node[inner sep=0pt] at (#1+7.6,1.075) {\includegraphics[width=2.15cm,height=2.15cm]{figures/img/align_#2_lens}};
      \end{scope}
      \draw[black!60,line width=0.5pt] (#1+7.6,1.075) circle[radius=1.075cm];
      \draw[black!60,line width=0.5pt] (#1+5.26+#3,#4) circle[radius=#5cm];
      \draw[black!60,line width=0.4pt,shorten <=#5cm,shorten >=1.075cm] (#1+5.26+#3,#4) -- (#1+7.6,1.075);}

    \begin{scope}[yshift=3.0cm]
\node[ei lbl,anchor=west] at (0,2.24) {\textbf{(a)} An example scenario: photograph, twin, and scene graph};
    \node[img] at (0,0) {\includegraphics[width=2.6cm]{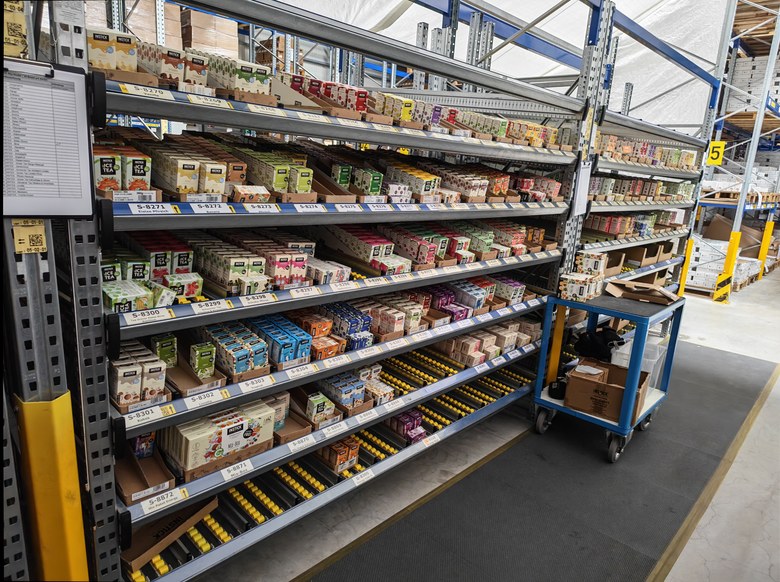}};
    \node[img] at (2.66,0) {\includegraphics[width=2.6cm]{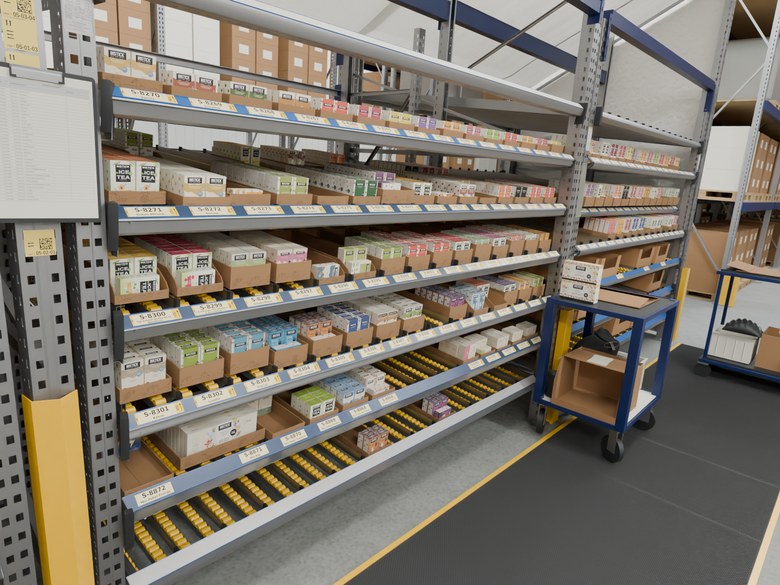}};
    \node[ei badge real,anchor=north west] at (0.06,1.89) {Real world};
    \node[ei badge sim,anchor=north west] at (2.72,1.89) {Simulation};
    \node[eimark] at (2.66+0.42*2.6,1.95*0.635) {1};
    \node[eimark] at (2.66+0.18*2.6,1.95*0.71) {2};
    \node[eimark] at (2.66+0.77*2.6,1.95*0.40) {3};
    \eitree{5.45}{0}{0}{\textbf{Scenario}}
    \eitree{5.45}{1}{1}{storage unit, 8.4\,m}
    \eitree{5.45}{2}{2}{level: 30 openings\enspace\textbf{1}}
    \eitree{5.45}{3}{3}{one opening}
    \eitree{5.45}{4}{4}{object: 44\,g\enspace\textbf{2}}
    \eitree{5.45}{5}{4}{$\mu_s/\mu_k$ 0.55\,/\,0.42}
    \eitree{5.45}{6}{1}{cart: 34.5\,kg\enspace\textbf{3}}

\node[ei lbl,anchor=west] at (9.3,2.24) {\textbf{(b)} Suction cup: vacuum pressure over one replayed pick};
    \begin{scope}[xshift=9.9cm,yshift=0.36cm]
      \draw[black!60,line width=0.4pt] (0,0) -- (7.6,0);
      \draw[black!60,line width=0.4pt] (0,0) -- (0,1.45);
      \foreach \yv in {0,30,60}{\draw[black!60,line width=0.4pt] (-0.05,\yv*0.0215) -- (0,\yv*0.0215);\node[ei note,anchor=east] at (-0.07,\yv*0.0215) {\yv};}
      \foreach \xv/\xl in {0/0,10/10,20/20\,s}{\draw[black!60,line width=0.4pt] (\xv*0.36,-0.05) -- (\xv*0.36,0);\node[ei note,anchor=north] at (\xv*0.36,-0.06) {\xl};}
      \begin{scope}[x=0.36cm,y=0.0215cm]
        \draw[eiSim,line width=0.9pt,line join=round] plot coordinates {\eivacuumtwin};
        \draw[eiReal,line width=0.5pt,line join=round] plot coordinates {\eivacuumreal};
      \end{scope}
      \node[ei note,anchor=west] at (0.03,1.55) {kPa};
      \draw[eiReal,line width=0.5pt] (1.9,0.86) -- (2.25,0.86); \node[ei lbl,anchor=west] at (2.28,0.86) {real};
      \draw[eiSim,line width=0.9pt] (3.3,0.86) -- (3.65,0.86);  \node[ei lbl,anchor=west] at (3.68,0.86) {twin};
      \node[ei lbl] at (3.5,0.45) {median gap \textbf{1.2\,kPa}};
    \end{scope}
    \end{scope}

\node[ei lbl,anchor=west] at (0,2.42) {\textbf{(c)} Suction cup: the bellows compresses and tilts as the cup meets an object};
    \eipair{0}{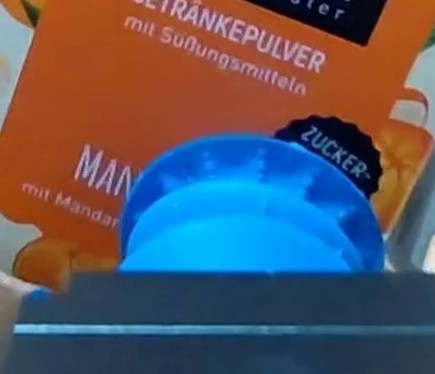}{0.575}{0.376}{0.38}
    \node[read] at (0,-0.25) {bellows bending stiffness \textbf{0.156\,N\,m/rad}, stroke \textbf{19\,mm}};
    \node[read,text=eiMute] at (0,-0.54) {stiffness fitted to the lean of a carried object in depth images, 0.20\textdegree{} RMS};
\node[ei lbl,anchor=west] at (9.3,2.42) {\textbf{(d)} Adaptive gripper: one finger folds as its spring-loaded rod is drawn out};
    \eipair{9.3}{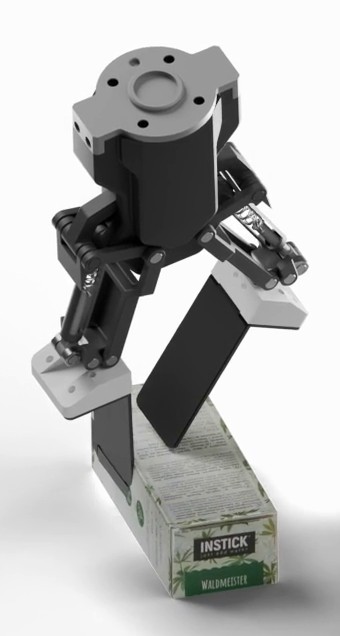}{0.819}{1.443}{0.156}
    \node[read] at (9.3,-0.25) {rod drawn out \textbf{11.0\,mm}, the limit of the CAD geometry; finger folded \textbf{32\textdegree{}}};
    \node[read,text=eiMute] at (9.3,-0.54) {object left to physics: the finger settles at 20.1\textdegree{} in the twin, 20.8\textdegree{} real};
  \end{tikzpicture}
  \caption{The twin is structured and physics-aligned with the real world and the real robot. (a)~A photo of an example scenario and a render of its twin from the same viewpoint, with the twin's scene graph. (b)~The suction cup: vacuum pressure over one replayed pick. (c,\,d)~Each end effector at one instant in the wrist camera's view, on the real robot and in the twin, next to a rendering of its mechanism: (c)~the bellows of the suction cup as the cup meets an object; (d)~the linkage of the adaptive gripper and the spring inside its rod, when one fingertip presses on an object that lies flat and the rod is drawn out farthest.}
  \label{fig:alignment}\vspace{-0.8em}
\end{figure*}
\begin{figure*}[t]
  \centering
  \begin{tikzpicture}[ei,x=1cm,y=1cm]
    \tikzset{
      stage/.style={draw=black!65,line width=0.45pt,rounded corners=1.5pt,fill=white,minimum width=2.1cm,minimum height=0.74cm,inner sep=0pt},
      row/.style={ei lbl,anchor=west,inner sep=0pt},
      cell/.style={ei lbl,inner sep=0pt},
      cellnote/.style={ei note},
    }
    \foreach \xa/\xb/\name in {1.87/6.43/policy computer,6.47/8.73/robot computer,8.77/11.03/arm controller,11.07/15.63/every joint,15.67/17.93/arm}{
      \fill[black!6,rounded corners=2pt] (\xa,2.42) rectangle (\xb,3.68);
      \node[ei note,anchor=south] at ({(\xa+\xb)/2},3.36) {\name};
    }
    \foreach \cx/\name/\sub [count=\i] in {
      3.0/Policy host/{the statechart},
      5.3/Network/{Wi-Fi, clocks},
      7.6/Receiver/{replays plans},
      9.9/Control board/{control law},
      12.2/Servo drive/{closed firmware},
      14.5/Motor{,} gearbox/{and encoder},
      16.8/Arm and tool/{coupled load}}{
      \node[stage] (s\i) at (\cx,2.9) {};
      \node[ei lbl] at (\cx,3.05) {\textbf{\name}};
      \node[ei note] at (\cx,2.76) {\sub};
    }
    \foreach \i [evaluate=\i as \j using int(\i+1)] in {1,...,6}{\draw[ei edge] (s\i) -- (s\j);}
    \draw[eiInk,line width=0.6pt] (0,2.24) -- (17.95,2.24);
    \node[row,text=eiReal] at (0,2.03) {\textbf{Real robot}};
    \node[row,text=eiMute] at (0,1.76) {measured timing};
    \foreach \cx/\txt in {3.0/20\,ms tick,5.3/14\,ms{,} up to 38\,ms,7.6/2\,ms tick,9.9/1.4\,ms + shaping,12.2/no added delay,14.5/4--10\,ms,16.8/0--15\,ms late}{
      \node[cell] at (\cx,1.895) {\txt};
    }
    \draw[black!30,line width=0.3pt] (0,1.55) -- (17.95,1.55);
    \node[row,text=eiSim] at (0,1.34) {\textbf{Twin}};
    \node[row,text=eiMute] at (0,1.07) {modeled by};
    \foreach \cx/\txt in {3.0/same code,5.3/measured delays,7.6/same code,9.9/white-box control law,12.2/identification,14.5/identification,16.8/identification}{
      \node[cell] at (\cx,1.205) {\txt};
    }
    \draw[black!30,line width=0.3pt] (0,0.86) -- (17.95,0.86);
    \node[row] at (0,0.65) {\textbf{Sim-to-real gap}};
    \node[row,text=eiMute] at (0,0.38) {same input};
    \foreach \cx/\la/\lb in {
      5.3/{clock offset}/{0.9\,ms},
      7.6/{joint targets}/{6\,\textmu rad},
      9.9/{servo targets}/{0.03\,mrad RMS},
      13.35/{joint position, held-out recordings}/{1.7\,mrad RMS},
      16.8/{tool path, p95}/{0.6\,mm}}{
      \node[cellnote] at (\cx,0.65) {\la};
      \node[cell] at (\cx,0.38) {\lb};
    }
    \draw[eiInk,line width=0.6pt] (0,0.17) -- (17.95,0.17);
  \end{tikzpicture}
  \caption{Every stage from command to joint, aligned in timing and dynamics. For each stage of the command-to-joint chain, the rows give the timing measured on the real robot, how the twin models the stage, and the sim-to-real gap when the twin and the real robot receive the same input. Identification means that the model is fitted to recordings of the robot.}
  \label{fig:chain}\vspace{-0.8em}
\end{figure*}

The purpose of the proving ground is simple: what we verify in the twin is what we deploy on the robot.
A program that passes all checks in the twin should transfer zero-shot to the real robot.

\noindent\textbf{Structured, sim-ready scenarios.}\label{sec:assets}
We replicate each scenario into a digital twin that is a scene graph of individual assets, not a scanned mesh (Fig.~\ref{fig:alignment}a).
Every asset, whether a piece of furniture, an appliance, a container, or an object, is modeled once, stored in a sim-ready asset library, and reused in every scenario where it appears.
Each asset has separate geometry for rendering, planning, and contact physics, together with its mass, friction, and articulation.
A skill reads the geometry it needs from the scene graph, such as the position and clearance of an opening (Sec.~\ref{sec:real-time}); it never relies on hard-coded positions or on the name of an asset.
We reuse the state estimator in the same way: the object pose tracker is a single model with frozen weights that takes the surface of an asset as object tokens together with the image, so a new object needs no training.

\noindent\textbf{Physics alignment.}\label{sec:physics}
We align the physics of the twin with real measurements and do not judge it by visual similarity.
We replay the recorded joint motion of a real execution in the twin and leave everything else to the simulated physics.
We then compare the twin with the recording in camera images from the same viewpoint, joint torques, and end-effector signals such as vacuum pressure, and adjust the twin where they differ.
In the twin, an end effector holds an object through simulated contact or suction; the object is never attached rigidly to the hand.
We model the suction cup as a pneumatic system that includes the flow of the pump, the leakage at the lip, and the air that passes through the surface of the object.
Over a replayed pick, the simulated vacuum pressure follows the measured one with a median difference of 1.2\,kPa (Fig.~\ref{fig:alignment}b).
We also model the bellows of the cup, which compresses and tilts when the cup meets an object (Fig.~\ref{fig:alignment}c); we fit its bending stiffness, 0.156\,N\,m/rad, to how far a carried object leans under its own weight in the depth images of the wrist camera.
We model the adaptive gripper with its passive, spring-loaded linkage: when one fingertip presses on a misaligned object, the rod of that finger is drawn out, the finger folds, and the gripper still holds the object, as the real gripper does (Fig.~\ref{fig:alignment}d), whereas a simple parallel-jaw model would squeeze the object out.
In a replay of such a grasp with the object left to physics, the finger settles at a fold of 20.1$^\circ$ in the twin and 20.8$^\circ$ on the real gripper.

\noindent\textbf{Command-to-joint chain.}\label{sec:chain}
We apply real2sim2real to the robot itself as well.
The twin models every stage that a command passes through on the real robot before a joint moves, so a command experiences the same delays and dynamics in simulation as on the real robot (Fig.~\ref{fig:chain}).
Where we have the source code, the twin executes the same code or a white-box model of it; only the servo drives, whose firmware is closed, and the mechanical parts are identified from recordings of the robot.

\noindent\textbf{Online update.}\label{sec:update}
After deployment, we keep updating the twin: we update the scene from the cameras of the robot, and the parameters of assets and physics, such as mass and friction, from recordings of real executions.
We specify a range for every uncertain quantity, from object placement and friction to state estimation error and delay.
In each iteration, the twin samples from these ranges~\cite{tobin2017domain,peng2018sim}, and we narrow them with recordings from the real robot~\cite{chebotar2019closing,memmel2024asid}, so the real world stays within the conditions that the program has already seen in simulation.
\section{Real-Time, Closed-Loop, Scalable}\label{sec:properties}

\subsection{Real-Time: Pre-Compiled Skills}\label{sec:real-time}

\newcommand{\eigoalrack}{\fill[eigoal beam] (0,1259) rectangle (1327,1289);\fill[eigoal beam] (0,784) rectangle (1327,823);\draw[eigoal mouth] (27,1293) rectangle (166,1364);\draw[eigoal mouth] (202,1293) rectangle (344,1365);\draw[eigoal mouth] (455,1294) rectangle (599,1366);\draw[eigoal mouth] (603,1295) rectangle (742,1366);\draw[eigoal mouth] (747,1296) rectangle (886,1367);\draw[eigoal mouth] (959,1297) rectangle (1098,1368);\draw[eigoal mouth] (1160,1298) rectangle (1299,1369);\draw[eigoal basket] (5,1108) -- (5,824) -- (413,824) -- (413,1108) -- (347,1108) -- (347,942) -- (79,942) -- (79,1108) -- cycle;\draw[eigoal basket] (453,1114) -- (453,827) -- (857,827) -- (857,1114) -- (791,1114) -- (791,947) -- (523,947) -- (523,1114) -- cycle;\draw[eigoal basket] (888,1114) -- (888,829) -- (1290,829) -- (1290,1114) -- (1221,1114) -- (1221,950) -- (953,950) -- (953,1114) -- cycle;\fill[eigoal beam] (-1,239) rectangle (1326,291);\draw[eigoal lower] (35,293) rectangle (440,545);\draw[eigoal lower] (447,284) rectangle (856,545);\draw[eigoal lower] (882,266) rectangle (1296,535);}
\expandafter\newcommand\csname eigoallanea\endcsname{(96,1501)}
\expandafter\newcommand\csname eigoallaneb\endcsname{(273,1501)}
\expandafter\newcommand\csname eigoallanec\endcsname{(527,1501)}
\expandafter\newcommand\csname eigoallaned\endcsname{(672,1501)}
\expandafter\newcommand\csname eigoallanee\endcsname{(816,1501)}
\expandafter\newcommand\csname eigoallanef\endcsname{(1028,1501)}
\expandafter\newcommand\csname eigoallaneg\endcsname{(1230,1501)}
\expandafter\newcommand\csname eigoalbasketa\endcsname{(209,824)}
\expandafter\newcommand\csname eigoalbasketb\endcsname{(655,827)}
\expandafter\newcommand\csname eigoalbasketc\endcsname{(1089,829)}
\newcommand{\eigoalothers}{\draw[eigoal other] plot coordinates {(38,1372) (37,1383) (37,1412) (38,1432) (38,1432) (38,1432) (38,1432) (38,1432) (38,1432) (38,1432) (39,1432) (43,1428) (52,1417) (67,1401) (84,1380) (102,1357) (120,1334) (137,1310) (153,1287) (168,1264) (181,1241) (193,1220) (202,1199) (209,1180) (213,1162) (214,1146) (214,1136) (214,1121) (213,1106) (213,1092) (213,1077) (213,1062) (212,1047) (212,1032) (212,1017) (211,1003) (211,988) (211,988)};\draw[eigoal other] plot coordinates {(38,1372) (37,1383) (37,1412) (38,1432) (38,1432) (38,1432) (38,1432) (38,1432) (38,1432) (64,1427) (92,1400) (101,1386) (97,1377) (92,1364) (89,1347) (92,1326) (105,1301) (130,1273) (169,1245) (223,1217) (291,1193) (375,1173) (472,1158) (580,1151) (658,1150) (658,1135) (658,1120) (658,1105) (658,1090) (657,1076) (657,1061) (657,1046) (657,1031) (657,1016) (657,1002) (657,992) (657,992)};\draw[eigoal other] plot coordinates {(38,1372) (37,1383) (37,1412) (38,1432) (38,1432) (38,1432) (38,1432) (38,1432) (38,1432) (98,1432) (164,1429) (239,1417) (269,1410) (268,1402) (272,1385) (291,1356) (332,1316) (398,1270) (494,1225) (621,1189) (777,1166) (956,1155) (1085,1154) (1085,1139) (1085,1124) (1085,1109) (1085,1094) (1085,1079) (1085,1064) (1085,1049) (1085,1034) (1085,1020) (1085,1004) (1085,994) (1085,994)};\draw[eigoal other] plot coordinates {(145,1372) (146,1383) (146,1413) (146,1434) (146,1434) (147,1434) (147,1434) (148,1434) (148,1434) (149,1434) (149,1432) (148,1425) (146,1409) (143,1385) (140,1357) (137,1328) (133,1299) (131,1271) (128,1245) (126,1221) (124,1200) (123,1180) (122,1162) (122,1152) (121,1137) (121,1122) (121,1108) (121,1093) (120,1078) (120,1064) (120,1049) (119,1034) (119,1020) (119,1005) (118,990) (118,990)};\draw[eigoal other] plot coordinates {(145,1372) (146,1383) (146,1413) (146,1434) (146,1434) (147,1434) (147,1434) (148,1434) (148,1434) (286,1392) (445,1242) (565,1156) (565,1141) (565,1126) (565,1112) (565,1097) (565,1082) (565,1068) (565,1053) (565,1038) (565,1023) (565,1009) (564,994) (564,994)};\draw[eigoal other] plot coordinates {(145,1372) (146,1383) (146,1413) (146,1434) (146,1434) (147,1434) (147,1434) (148,1434) (148,1434) (294,1401) (442,1370) (595,1341) (784,1252) (993,1160) (993,1150) (993,1135) (993,1121) (993,1106) (993,1091) (993,1076) (993,1061) (993,1046) (993,1031) (993,1017) (993,1002) (993,997)};\draw[eigoal other] plot coordinates {(477,1396) (477,1408) (477,1437) (477,1466) (477,1468) (478,1468) (479,1468) (479,1468) (480,1468) (422,1439) (363,1343) (295,1233) (214,1202) (214,1192) (213,1177) (213,1162) (213,1148) (213,1133) (212,1118) (212,1104) (211,1089) (211,1074) (211,1059) (211,1045) (210,1030) (210,1020) (210,1020)};\draw[eigoal other] plot coordinates {(477,1396) (477,1408) (477,1437) (477,1466) (477,1468) (478,1468) (479,1468) (479,1468) (480,1468) (544,1414) (595,1323) (637,1231) (657,1192) (657,1187) (657,1173) (657,1158) (657,1143) (657,1128) (657,1113) (657,1098) (657,1084) (657,1069) (656,1054) (656,1039) (656,1024) (656,1024)};\draw[eigoal other] plot coordinates {(477,1396) (477,1408) (477,1437) (477,1466) (477,1468) (478,1468) (479,1468) (479,1468) (480,1468) (487,1448) (493,1428) (499,1402) (503,1380) (590,1355) (715,1309) (833,1293) (970,1219) (1085,1190) (1085,1187) (1085,1176) (1085,1161) (1085,1146) (1085,1131) (1085,1116) (1085,1101) (1085,1086) (1085,1071) (1085,1056) (1085,1042) (1085,1026) (1085,1026)};\draw[eigoal other] plot coordinates {(684,1397) (684,1408) (684,1438) (684,1467) (684,1467) (684,1467) (684,1467) (683,1467) (683,1467) (672,1440) (660,1416) (650,1398) (641,1391) (541,1275) (393,1162) (286,1206) (214,1200) (214,1186) (213,1171) (213,1156) (213,1142) (213,1127) (212,1112) (212,1098) (212,1083) (211,1068) (211,1054) (211,1039) (210,1024) (210,1019)};\draw[eigoal other] plot coordinates {(684,1397) (684,1408) (684,1438) (684,1467) (684,1467) (684,1467) (684,1467) (683,1467) (683,1467) (684,1418) (671,1328) (661,1222) (657,1191) (657,1182) (657,1167) (657,1152) (657,1137) (657,1122) (657,1107) (657,1092) (657,1078) (657,1063) (657,1048) (656,1033) (656,1023) (656,1023)};\draw[eigoal other] plot coordinates {(684,1397) (684,1408) (684,1438) (684,1467) (684,1467) (684,1467) (684,1467) (683,1467) (683,1467) (683,1467) (685,1466) (694,1460) (710,1448) (730,1434) (753,1419) (776,1403) (800,1386) (824,1370) (849,1353) (873,1336) (897,1319) (921,1303) (945,1286) (969,1270) (992,1254) (1014,1239) (1035,1224) (1054,1211) (1070,1200) (1081,1192) (1085,1189) (1085,1188) (1085,1180) (1085,1165) (1085,1150) (1085,1135) (1085,1120) (1085,1105) (1085,1090) (1085,1075) (1085,1060) (1085,1046) (1085,1031) (1085,1026)};\draw[eigoal other] plot coordinates {(764,1396) (763,1408) (763,1438) (763,1468) (764,1469) (764,1469) (764,1469) (764,1469) (728,1472) (614,1486) (508,1455) (344,1330) (214,1201) (214,1186) (213,1171) (213,1157) (213,1142) (212,1127) (212,1113) (212,1098) (211,1083) (211,1069) (211,1054) (210,1039) (210,1025) (210,1020)};\draw[eigoal other] plot coordinates {(764,1396) (763,1408) (763,1438) (763,1468) (764,1469) (764,1469) (764,1469) (764,1469) (764,1456) (753,1402) (730,1319) (698,1233) (657,1192) (657,1189) (657,1177) (657,1162) (657,1148) (657,1133) (657,1118) (657,1103) (657,1088) (657,1073) (656,1058) (656,1043) (656,1028) (656,1024)};\draw[eigoal other] plot coordinates {(764,1396) (763,1408) (763,1438) (763,1468) (764,1469) (764,1469) (764,1469) (764,1469) (764,1469) (765,1469) (771,1463) (784,1452) (802,1436) (822,1419) (843,1400) (866,1381) (888,1362) (910,1342) (933,1322) (955,1303) (977,1284) (998,1265) (1019,1247) (1039,1230) (1056,1214) (1071,1202) (1081,1193) (1085,1190) (1085,1189) (1085,1180) (1085,1166) (1085,1151) (1085,1136) (1085,1121) (1085,1106) (1085,1091) (1085,1076) (1085,1061) (1085,1046) (1085,1031) (1085,1026)};\draw[eigoal other] plot coordinates {(1061,1375) (1062,1386) (1062,1415) (1062,1438) (1062,1438) (1062,1438) (1062,1438) (1062,1438) (1015,1438) (874,1438) (737,1438) (607,1438) (441,1416) (298,1353) (222,1259) (206,1184) (215,1150) (214,1135) (214,1121) (214,1106) (213,1092) (213,1077) (213,1062) (212,1048) (212,1033) (212,1019) (211,1004) (211,990) (211,990)};\draw[eigoal other] plot coordinates {(1061,1375) (1062,1386) (1062,1415) (1062,1438) (1062,1438) (1062,1438) (1062,1438) (1062,1438) (1062,1438) (1062,1438) (1063,1433) (1065,1421) (1067,1400) (1070,1373) (1073,1344) (1076,1314) (1078,1286) (1081,1260) (1082,1235) (1084,1213) (1085,1192) (1085,1174) (1085,1158) (1085,1148) (1085,1134) (1085,1119) (1085,1104) (1085,1089) (1085,1075) (1085,1060) (1085,1045) (1085,1031) (1085,1016) (1085,1001) (1085,996)};\draw[eigoal other] plot coordinates {(1162,1373) (1162,1384) (1162,1413) (1162,1442) (1162,1443) (1162,1443) (1163,1443) (1163,1443) (1013,1443) (866,1443) (726,1443) (597,1443) (453,1433) (304,1382) (222,1300) (197,1226) (204,1184) (214,1150) (214,1141) (214,1126) (213,1112) (213,1097) (213,1082) (213,1068) (212,1053) (212,1038) (212,1024) (211,1009) (211,995) (211,990)};\draw[eigoal other] plot coordinates {(1162,1373) (1162,1384) (1162,1413) (1162,1442) (1162,1443) (1162,1443) (1163,1443) (1163,1443) (1080,1438) (958,1436) (843,1426) (747,1402) (676,1364) (633,1313) (617,1260) (623,1218) (639,1187) (658,1154) (658,1144) (658,1130) (658,1115) (658,1101) (657,1086) (657,1072) (657,1057) (657,1042) (657,1028) (657,1013) (657,999) (657,994)};}
\newcommand{\eigoalpathB}{(1061,1375) (1062,1376) (1062,1396) (1062,1415) (1062,1435) (1062,1438) (1062,1438) (1062,1438) (1062,1438) (1062,1438) (1062,1438) (1062,1438) (1062,1438) (1062,1438) (1061,1438) (1055,1435) (1046,1430) (1033,1424) (1019,1416) (1003,1408) (987,1400) (970,1391) (953,1382) (936,1372) (919,1363) (902,1353) (885,1343) (867,1333) (851,1323) (834,1313) (817,1302) (801,1292) (785,1281) (769,1271) (754,1260) (739,1249) (725,1238) (711,1226) (698,1215) (687,1204) (677,1192) (668,1180) (662,1169) (659,1158) (658,1153) (658,1143) (658,1133) (658,1123) (658,1113) (658,1103) (658,1094) (658,1084) (658,1074) (658,1064) (657,1054) (657,1044) (657,1034) (657,1024) (657,1014) (657,1004) (657,994) (657,994)}
\newcommand{\eigoalpickB}{(1061,1375)}
\newcommand{\eigoalreleaseB}{(657,994)}
\newcommand{\eigoalriseB}{62}
\newcommand{\eigoalslopeB}{27}
\newcommand{\eigoaltimeB}{17.8}
\newcommand{\eigoalpathA}{(1162,1373) (1162,1374) (1162,1394) (1162,1413) (1162,1433) (1162,1443) (1162,1443) (1162,1443) (1162,1443) (1163,1443) (1163,1443) (1163,1443) (1163,1443) (1163,1441) (1161,1437) (1158,1430) (1154,1419) (1149,1404) (1143,1388) (1136,1370) (1130,1351) (1123,1332) (1117,1313) (1112,1295) (1107,1278) (1102,1260) (1098,1244) (1094,1228) (1091,1214) (1089,1200) (1087,1187) (1086,1175) (1085,1164) (1085,1159) (1085,1149) (1085,1139) (1085,1129) (1085,1120) (1085,1110) (1085,1100) (1085,1090) (1085,1080) (1085,1070) (1085,1060) (1085,1051) (1085,1041) (1085,1031) (1085,1021) (1085,1011) (1085,1001) (1085,996) (1085,996)}
\newcommand{\eigoalpickA}{(1162,1373)}
\newcommand{\eigoalreleaseA}{(1085,996)}
\newcommand{\eigoalriseA}{68}
\newcommand{\eigoalslopeA}{27}
\newcommand{\eigoaltimeA}{16.3}
\newcommand{\eigoalplanned}{21}
\newcommand{\eigoalcount}{21}
 \begin{figure*}[t]
  \centering
  \begin{tikzpicture}[x=1cm,y=1cm,font=\footnotesize,line cap=round,line join=round,>={Stealth[length=3.4pt,width=2.8pt]}]
    \tikzset{
      eigoal beam/.style={black!22},
      eigoal mouth/.style={draw=black!60,line width=0.35pt},
      eigoal basket/.style={draw=black!60,line width=0.35pt},
      eigoal lower/.style={draw=black!35,line width=0.35pt,fill=white},
      eigoal other/.style={draw=black!32,line width=0.3pt},
      eipanel/.style={font=\footnotesize,anchor=base west,inner sep=0pt},
      onphoto/.style={fill=white,fill opacity=0.85,text opacity=1,inner sep=1.2pt,font=\scriptsize},
      eistep/.style={->,line width=0.7pt,draw=black!70},
    }
\node[eipanel] at (0,4.32) {(a) An example goal domain $\mathcal{G}$};
    \node[inner sep=0pt,anchor=south west] (photo) at (0,0.72) {\includegraphics[width=4.4cm]{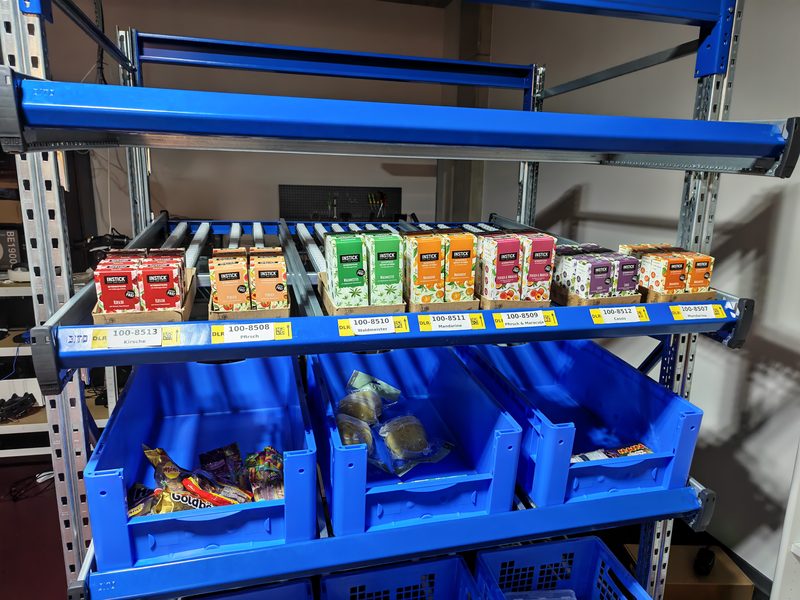}};
    \foreach \fx/\fy [count=\i] in {0.175/0.385,0.31/0.385,0.452/0.355,0.55/0.35,0.645/0.355,0.745/0.38,0.845/0.38}{
      \node[onphoto] at (\fx*4.4,0.72+3.3-\fy*3.3) {$\ell_{\i}$};
    }
    \foreach \fx/\fy [count=\i] in {0.25/0.86,0.53/0.83,0.77/0.79}{
      \node[onphoto] at (\fx*4.4,0.72+3.3-\fy*3.3) {$b_{\i}$};
    }
    \node[anchor=base,inner sep=0pt] at (2.2,0.3) {$\mathcal{G}=\{\ell_1,\dots,\ell_7\}\times\{b_1,b_2,b_3\}$};

    \draw[eistep] (4.52,2.4) -- (4.9,2.4);

\node[eipanel] at (5.02,4.32) {(b) One program plans every goal: \eigoalplanned{} of \eigoalcount{} goals, 0 lines changed};
\draw[black!55,line width=0.4pt] (5.02,1.5) rectangle (9.3,4.12);
    \node[anchor=base west,inner sep=0pt] at (5.12,3.83) {\textsc{PickAndPlaceOne}$\,(\ell,b;\,\theta)$};
    \draw[black!30,line width=0.3pt] (5.02,3.72) -- (9.3,3.72);
    \foreach \k/\name/\args in {
      1/reach/{T_c,\mathcal{O}_\ell},
      2/enter/{T_c,\mathcal{O}_\ell;\sigma},
      3/hold/{T_c},
      4/extract/{T_c,\mathcal{O}_\ell;\delta},
      5/carry/{\mathcal{O}_\ell,\mathcal{O}_b;\delta},
      6/insert/{T_s,\mathcal{O}_b;\beta_{\max},\rho},
      7/release/{T_s},
      8/retreat/{T_s,\mathcal{O}_b}}{
      \node[anchor=base east,inner sep=0pt,text=black!55,font=\scriptsize] at (5.32,3.76-\k*0.27) {\k};
      \node[anchor=base west,inner sep=0pt,font=\scriptsize] at (5.42,3.76-\k*0.27) {$W_{\k}\gets\phi_{\mathrm{\name}}(\args)$};
    }
\node[anchor=base west,inner sep=0pt,font=\scriptsize] at (5.02,1.2) {goal};
    \node[anchor=base,inner sep=0pt,font=\scriptsize] at (6.75,1.2) {lift (mm)};
    \node[anchor=base,inner sep=0pt,font=\scriptsize] at (7.8,1.2) {$\beta^\star$ (\textdegree)};
    \node[anchor=base,inner sep=0pt,font=\scriptsize] at (8.8,1.2) {trip (s)};
    \draw[black!60,line width=0.4pt] (5.02,1.1) -- (9.3,1.1);
    \draw[line width=1.0pt] (5.02,0.86) -- (5.42,0.86);
    \node[anchor=base west,inner sep=0pt,font=\scriptsize] at (5.5,0.78) {$(\ell_7,b_3)$};
    \node[anchor=base,inner sep=0pt,font=\scriptsize] at (6.75,0.78) {\eigoalriseA};
    \node[anchor=base,inner sep=0pt,font=\scriptsize] at (7.8,0.78) {\eigoalslopeA};
    \node[anchor=base,inner sep=0pt,font=\scriptsize] at (8.8,0.78) {\eigoaltimeA};
    \draw[line width=1.0pt,dash pattern=on 2.2pt off 1.4pt] (5.02,0.5) -- (5.42,0.5);
    \node[anchor=base west,inner sep=0pt,font=\scriptsize] at (5.5,0.42) {$(\ell_6,b_2)$};
    \node[anchor=base,inner sep=0pt,font=\scriptsize] at (6.75,0.42) {\eigoalriseB};
    \node[anchor=base,inner sep=0pt,font=\scriptsize] at (7.8,0.42) {\eigoalslopeB};
    \node[anchor=base,inner sep=0pt,font=\scriptsize] at (8.8,0.42) {\eigoaltimeB};
    \draw[black!60,line width=0.4pt] (5.02,0.3) -- (9.3,0.3);
\begin{scope}[shift={(9.62,-0.37)},x=0.00275cm,y=0.00275cm]
      \clip (-20,225) rectangle (1370,1640);
      \eigoalrack
      \eigoalothers
      \draw[line width=1.0pt,dash pattern=on 2.2pt off 1.4pt] plot coordinates {\eigoalpathB};
      \draw[line width=1.0pt] plot coordinates {\eigoalpathA};
\foreach \g in {A,B}{
        \fill \csname eigoalpick\g\endcsname circle[radius=17];
        \draw[fill=white,line width=0.7pt] \csname eigoalrelease\g\endcsname circle[radius=17];
      }
      \fill (455,640) circle[radius=17]; \node[anchor=west,inner sep=0pt,font=\scriptsize] at (490,640) {hold};
      \draw[fill=white,line width=0.7pt] (760,640) circle[radius=17]; \node[anchor=west,inner sep=0pt,font=\scriptsize] at (795,640) {release};
      \foreach \n [count=\i] in {a,b,c,d,e,f,g}{\node[anchor=south,inner sep=1.5pt,font=\scriptsize] at \csname eigoallane\n\endcsname {$\ell_{\i}$};}
      \foreach \n [count=\i] in {a,b,c}{\node[anchor=north,inner sep=2pt,font=\scriptsize] at \csname eigoalbasket\n\endcsname {$b_{\i}$};}
    \end{scope}

    \draw[eistep] (13.42,2.4) -- (13.8,2.4);

\node[eipanel] at (13.92,4.32) {(c) The same program on the real robot};
    \foreach \gy/\run/\goal in {2.52/run41/{(\ell_7,b_3)},0.72/run88/{(\ell_6,b_2)}}{
      \node[inner sep=0pt,anchor=south west] at (13.92,\gy) {\includegraphics[width=2.05cm]{figures/img/goals_\run_pick}};
      \node[inner sep=0pt,anchor=south west] at (16.05,\gy) {\includegraphics[width=2.05cm]{figures/img/goals_\run_place}};
    }
    \node[onphoto,anchor=north west] at (13.96,4.07) {\tikz[baseline=-0.6ex]{\draw[line width=1.0pt] (0,0) -- (0.36,0);}\,$(\ell_7,b_3)$};
    \node[onphoto,anchor=north west] at (13.96,2.27) {\tikz[baseline=-0.6ex]{\draw[line width=1.0pt,dash pattern=on 2.2pt off 1.4pt] (0,0) -- (0.36,0);}\,$(\ell_6,b_2)$};
    \node[anchor=base,inner sep=0pt,font=\scriptsize] at (14.945,0.42) {hold ($W_3$)};
    \node[anchor=base,inner sep=0pt,font=\scriptsize] at (17.075,0.42) {release ($W_7$)};
  \end{tikzpicture}
  \caption{One program serves every goal. (a)~In the shelf experiment, a goal $g=(\ell,b)$ is a lane $\ell$ to pick from and a basket $b$ to place into: $7\times3=21$ goals. (b)~For every goal, the program executes the same eight phases, and only their inputs change: phases 1--4 pick from opening $\ell$ (its geometry $\mathcal{O}_\ell$ and the contact pose $T_c$), phase 5 carries the object from $\ell$ to $b$, and phases 6--8 place it into opening $b$ ($\mathcal{O}_b$ and the set-down pose $T_s$). The program plans the motion for all 21~goals with no line of code changed; the table and the paths of the held object show two of them. (c)~The real robot executing these two goals.}
  \label{fig:goals}\vspace{-0.8em}
\end{figure*}
 \begin{algorithm}[t]
\caption{\textsc{PickAndPlaceOne}: one pre-compiled program for every goal in its goal domain $\mathcal{G}$}
\label{alg:pickplace}
\footnotesize
\begin{algorithmic}[1]
\Require goal $g=(\ell,b)\in\mathcal{G}$; state $x$; parameters $\theta=(\sigma,\delta,\beta_{\max},\rho)$; pre-compiled knowledge $\mathcal{K}$
\Ensure trajectory $q(t)$ of the whole trip in eight phases, or a refusal
\State $\mathcal{O}_\ell\gets\Call{Opening}{x,\ell}$;\ \ $\mathcal{O}_b\gets\Call{Opening}{x,b}$ \Comment{$\mathcal{O}=(T,\alpha,s,e,c)$}
\For{$(T_c,T_s)\in\Call{Candidates}{x,\mathcal{O}_\ell,\mathcal{O}_b}$} \Comment{by cost}
  \State $W_1\gets\phi_{\mathrm{reach}}(T_c,\mathcal{O}_\ell)$ \Comment{to a standoff out of the mouth}
  \State $W_2\gets\phi_{\mathrm{enter}}(T_c,\mathcal{O}_\ell;\sigma)$ \Comment{down slope $\sigma$ onto $T_c$}
  \State $W_3\gets\phi_{\mathrm{hold}}(T_c)$ \Comment{until the tool reports \emph{held}}
  \State $W_4\gets\phi_{\mathrm{extract}}(T_c,\mathcal{O}_\ell;\delta)$ \Comment{over the sill by $\delta$, then out}
  \State $W_5\gets\phi_{\mathrm{carry}}(\mathcal{O}_\ell,\mathcal{O}_b;\delta)$ \Comment{arc to $b$'s approach line}
  \State $W_6\gets\phi_{\mathrm{insert}}(T_s,\mathcal{O}_b;\beta_{\max},\rho)$ \Comment{slope $\beta^\star$, onto $T_s$}
  \State $W_7\gets\phi_{\mathrm{release}}(T_s)$ \Comment{until \emph{released}}
  \State $W_8\gets\phi_{\mathrm{retreat}}(T_s,\mathcal{O}_b)$ \Comment{back along the approach line}
  \State $p\gets\Call{Stance}{W_{1:8};\mathcal{K}}$ \Comment{base pose}
  \State $Q\gets\Call{SolveArm}{W_{1:8},p;\mathcal{K}}$ \Comment{one IK branch}
  \State $Q\gets\Call{Clear}{Q,x;\mathcal{K}}$ \Comment{whole-body clearance}
  \State $q(t)\gets\Call{TimeOptimal}{Q;\mathcal{K}}$ \Comment{from $(q,\dot q,\ddot q)$ at $t_0$}
  \If{every step succeeded} \Return $q(t)$ \EndIf
\EndFor
\State \Return refusal, naming the condition that fails
\end{algorithmic}\vspace{-0.4em}
\end{algorithm}
 
Pre-compiled means that the knowledge about the robot and the world, which we denote by $\mathcal{K}$, is prepared ahead of time: closed-form inverse kinematics, a whole-body reachability map, collision geometry, and the limits of the robot.
No trajectory is stored: when a request arrives, the skill uses $\mathcal{K}$ to solve for one.

\noindent\textbf{A skill is a parametric trajectory.}
A skill is a parametric code-as-policy~\cite{liang2023code,dasilva2012learning} over a goal domain $\mathcal{G}$, the set of task goals that we specify for it.
Our running example is \textsc{PickAndPlaceOne}: a goal $g=(\ell,b)\in\mathcal{G}$ specifies the opening $\ell$ to pick an object from and the opening $b$ to place it into (Fig.~\ref{fig:goals}a).
Given a goal, this skill reads from the state $x$ the geometry $\mathcal{O}=(T,\alpha,s,e,c)$ of each opening (the frame of its mouth, the slope of its support, the height of its sill, its outer edge, and its ceiling) and the tool poses $T_c$ at contact with the object and $T_s$ at set-down.
On the real robot, $x$ is estimated by the object pose tracker (Sec.~\ref{sec:assets}) and by localization.
Its program is a parametric trajectory (Algorithm~\ref{alg:pickplace}): a fixed sequence of eight phase functions $\phi_k$, each of which computes a segment of tool waypoints $W_k$ in closed form from these quantities and the parameters $\theta$.
Among the parameters, $\sigma$ is the slope along which the tool moves down onto $T_c$, $\delta$ is the clearance by which the object passes over the sill, and $\beta_{\max}$ is the largest slope at which the object is inserted; the insert phase uses the gentlest slope $\beta^\star\le\beta_{\max}$ that clears the opening.

\noindent\textbf{Task-goal generalization.}
The phase functions only use quantities that are defined relative to the openings and the object, so if the whole arrangement is transformed by a rigid motion $A$ that preserves the vertical direction, the waypoints transform in the same way:
\begin{equation}\label{eq:equivariance}
\phi_k(AT_c,\,A\mathcal{O};\,\theta)=A\,\phi_k(T_c,\,\mathcal{O};\,\theta).
\end{equation}
A different goal therefore only changes the inputs of the program, not its code: one program serves every goal, and only the parameters vary (Fig.~\ref{fig:goals}).
We call this property \emph{task-goal generalization}: one pre-compiled skill computes a valid motion for any goal in its goal domain.
Like a generalized plan~\cite{silver2024generalized}, the skill solves a whole class of problems; unlike task and motion planning~\cite{garrett2021integrated}, it does not search at run time, and its computation time does not depend on the goal.
It refuses a goal outside the goal domain immediately and reports which condition is not met.
Task-goal generalization is not out-of-distribution generalization: it describes the set of goals that one program covers, and we verify this set in the twin before deployment.

\noindent\textbf{Whole-trip planning at the robot's limits.}
When the skill starts, it plans the whole trip at once (Algorithm~\ref{alg:pickplace}, lines 11--14): the base stance, one inverse-kinematics branch for all eight phases, whole-body clearance, and a time-optimal velocity profile.
The motion is also efficient: during pre-compilation, the coding agent optimizes every skill towards minimum execution time, that is, towards the joint speed and acceleration limits and the tool speed limit that we preset.
The motion must be collision-free and satisfy our smoothness criteria: the arm stops only to hold and to release the object, and it does not move back and forth.
It should be as smooth, as swift, and as direct as possible, so one of the preset limits is reached whenever the arm moves freely.
Planning the whole trip takes under 1\,s, and each state then only executes its segment of the trajectory.
One pick-and-place therefore follows another with only this pause in between to look and plan, and with no LLM inference when planning and acting (Sec.~\ref{sec:exp-real-time}).

\subsection{Closed-Loop: An Inner and an Outer Loop}\label{sec:closed-loop}

A pre-compiled program still faces imperfect perception and unexpected failures in the real world.
Two closed loops make it robust to both: an inner loop inside every atomic skill handles state estimation error, and an outer loop around the whole statechart handles failures during long-horizon tasks.

\noindent\textbf{Inner loop.}
The state estimators, namely localization and the object pose tracker, are never exact, and every atomic skill deals with their error in two ways (Fig.~\ref{fig:architecture}).

The first is \emph{noise tolerance}.
We specify the state estimation error as a range, together with the errors in docking, calibration, and timing (Sec.~\ref{sec:update}).
Instead of adding a safety margin for each source of error, we iterate the skill in the twin until it succeeds over all of these ranges.
If it then succeeds on $N\ge\ln(1/\eta)/\epsilon$ new random samples, its failure rate over the ranges is at most $\epsilon$ with confidence $1-\eta$~\cite{clopper1934use}.

The second is \emph{closed-loop refinement}, which corrects the remaining error during execution: the closer the robot gets, the better it sees.
Before the tool reaches the object, the robot looks at it from close range with its wrist camera, where the same perception error in pixels corresponds to a smaller object pose error (Fig.~\ref{fig:exp-noise}b).
From then on, every $\Delta=0.1$\,s, it updates the remaining waypoints with the latest object pose estimate and keeps the grasp, the base stance, and the inverse-kinematics branch.
Each refined segment starts from the currently commanded state, so position, velocity, and acceleration remain continuous; if a refinement cannot be connected to the current motion, the skill replans the whole trip (Sec.~\ref{sec:exp-closed-loop}, Fig.~\ref{fig:exp-noise}a).

\noindent\textbf{Outer loop.}
A long-horizon task can fail in ways that a single atomic skill cannot detect, for example when the robot drops an object while carrying it.
The outer loop is a vision monitor around the whole statechart: it watches the camera images, follows the execution trace, and reports facts and deviations to the statechart.
The monitor does not control the robot; only the statechart decides which recovery branch to enter.

This division of roles and the explicit node contracts make the system safe to deploy, because the robot can only take transitions that exist in its statechart.
When the robot drops an object, the statechart enters the corresponding recovery branch, and because the place state can only be entered while the object is held, the robot cannot try to place an object that it no longer has (Sec.~\ref{sec:exp-closed-loop}).
We test both loops in the twin first, where sensing, communication, and actuation are simulated with their measured noise and delay (Sec.~\ref{sec:chain}).

\subsection{Scalable: Teach Once, Transfer by Local Edits}\label{sec:scalable}

To scale to more tasks and scenarios, we need to do two things at low cost: teach the robot something new, and transfer what it can already do.

\noindent\textbf{Agentic RSI with human in the loop.}
We develop every program in the twin via agentic RSI with human in the loop.
A coding agent writes a version of the skill or the statechart.
The proving ground executes this version for all goals in the goal domain and under the specified noise ranges.
A checker then scores the result against physical criteria, such as no collision, a firm hold, accurate placement, motion within the joint limits, and the smoothness criteria of Sec.~\ref{sec:real-time}.
The agent reads the scores, revises the program, and repeats until all criteria pass.

Without human input, this loop can use a large number of tokens and still not find a behavior that a person could show in a few seconds (Sec.~\ref{sec:exp-scalable}).
We therefore keep a human in the loop, who gives guidance in one of three forms: a few photos, a sentence, or a guidebook that was written for people.
The agent turns each photo, and each clause of a sentence, into new states of the statechart.
A word from a human during the iterations becomes one more criterion for the checker, and the person approves the final result.
The person never teleoperates the robot and never provides demonstration trajectories.

\begin{figure}[t]
  \centering
  \begin{tikzpicture}[ei,x=1cm,y=1cm]
    \tikzset{
      took/.style={fill=white,fill opacity=0.9,text opacity=1,inner xsep=2.5pt,inner ysep=1.5pt,font=\sffamily\scriptsize,anchor=south west},
      under/.style={ei lbl,anchor=west,inner sep=0pt},
    }
    \useasboundingbox (0,-0.05) rectangle (8.85,5.36);
    \node[ei lbl,anchor=west] at (0,5.19) {\textbf{(a)} Photos: two of three};
    \node[inner sep=0pt,anchor=south west] at (0,2.98) {\includegraphics[width=2cm,height=2cm]{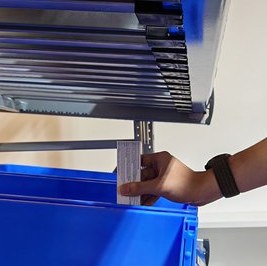}};
    \node[inner sep=0pt,anchor=south west] at (2.08,2.98) {\includegraphics[width=2cm,height=2cm]{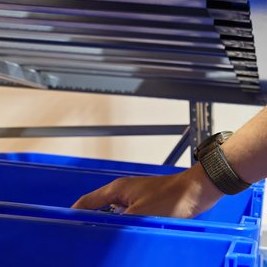}};
    \node[ei lbl,anchor=west] at (4.3,5.19) {\textbf{(b)} Sentences: two of seven};
    \node[ei card,anchor=north west,text width=4.15cm,inner xsep=5pt,inner ysep=3.5pt,align=left] at (4.3,4.98)
      {\textit{``Only the last joint, the one holding the end effector, is level; everything else slants together.''}\\[2pt]
       \textit{``The slant I mean is vertical: in and down at once, not sideways.''}};
    \node[ei lbl,anchor=west] at (0,2.72) {\textbf{(c)} What each kind of guidance leads to in the twin};
    \foreach \x/\img/\verdict in {0/photos_take_none/hits the rim,3.0/photos_take_text/presses the rail above,6.0/photos_take_photos/slants in}{
      \node[inner sep=0pt,anchor=south west] at (\x,0.92) {\includegraphics[width=2.85cm,height=1.6cm]{figures/img/\img}};
      \node[took] at (\x+0.05,0.97) {\verdict};
    }
    \foreach \x/\given/\sessions/\cost in {
      0/no guidance/0 of 5 sessions succeed/within 1.5M tokens,
      3.0/sentences/2 of 5 sessions succeed/750k tokens{,} 650 lines,
      6.0/photos and sentences/5 of 5 sessions succeed/40k tokens{,} 70 lines}{
      \node[under] at (\x,0.72) {\textbf{\given}};
      \node[under] at (\x,0.43) {\sessions};
      \node[under,text=eiMute] at (\x,0.14) {\cost};
    }
  \end{tikzpicture}
  \caption{Photos teach a slanted reach into a narrow basket that sentences alone often do not. (a)~Two of the three photos of a hand that the person gave. (b)~Two of the seven sentences. (c)~What each kind of guidance leads to in the twin: with no guidance, the object hits the rim of the basket; with the sentences alone, the forearm presses the rail above; with the photos and sentences, the arm slants in. Below each frame: how many of five sessions succeed, and the tokens and changed lines of code until the first success.}
  \label{fig:exp-photos}\vspace{-0.9em}
\end{figure}

\noindent\textbf{Teach once.}
As a result, when the robot faces a new failure or a new task, we only need to teach it once, with a few photos of a person's hands~\cite{wang2025seedo} or a single sentence, followed by 2--20 iterations in the twin (Fig.~\ref{fig:exp-sentence}).
Photos are often the better choice, because a motion such as a slanted reach is hard to describe precisely in a sentence but easy to see in a photo (Fig.~\ref{fig:exp-photos}).
A long-horizon task usually already has a guidebook that was written for people; we give it to the agent, and the agent turns it into one statechart (Sec.~\ref{sec:exp-case}).

\begin{figure}[t]
  \centering
  \begin{tikzpicture}[ei,x=1cm,y=1cm]
    \tikzset{
      st/.style={ei state,font=\sffamily\scriptsize,inner xsep=2.6pt,text height=0.17cm,text depth=0.05cm,inner ysep=1pt},
      chg/.style={draw=eiCap,line width=0.55pt,dash pattern=on 1.6pt off 1pt},
      grp/.style={draw=black!55,line width=0.4pt,rounded corners=2pt},
      grpname/.style={font=\sffamily\scriptsize,fill=white,inner xsep=1.5pt,inner ysep=0pt,anchor=west},
      panel/.style={font=\sffamily\scriptsize,anchor=base west,inner sep=0pt},
      post/.style={line width=0.5pt,line cap=butt},
      bed/.style={line width=0.4pt},
      worked/.style={line width=0.9pt},
      load/.style={line width=0.3pt,draw=black!70,fill=black!18},
      opening/.style={draw=white,line width=0.4pt,fill=eiCap},
    }
    \useasboundingbox (0,0) rectangle (8.85,3.43);

    \node[st,anchor=east] (place) at (8.85,2.86) {place};
    \node[st,anchor=east] (extract) at (7.6,2.86) {extract};
    \node[st,chg,left=0.2 of extract] (hold) {hold};
    \node[st,left=0.2 of hold] (enter) {enter};
    \node[st,left=0.36 of enter] (reach) {reach};
    \node[st,left=0.2 of reach] (plan) {plan};
    \node[st,left=0.2 of plan] (see) {look};
    \draw[grp] ([shift={(-0.1,-0.09)}]enter.south west) rectangle ([shift={(0.1,0.15)}]extract.north east);
    \draw[grp] ([shift={(-0.1,-0.17)}]see.south west) rectangle ([shift={(0.18,0.31)}]extract.north east);
    \node[grpname] at ([shift={(0.0,0.15)}]enter.north west) {lift out};
    \node[grpname] at ([shift={(0.0,0.31)}]see.north west) {pick};
    \draw[ei edge] (see) -- (plan);
    \draw[ei edge] (plan) -- (reach);
    \draw[ei edge] (reach) -- ([xshift=-0.1cm]enter.west);
    \draw[ei edge] (enter) -- (hold);
    \draw[ei edge] (hold) -- (extract);
    \draw[ei edge] ([xshift=0.18cm]extract.east) -- (place);
    \node[font=\sffamily\scriptsize\bfseries,anchor=base west,inner sep=0pt] at (0,2.94) {Skill};
    \node[ei note,anchor=base west] at (0,2.64) {as is};

    \node[chg,anchor=west,minimum width=5.85cm,minimum height=0.32cm,inner sep=0pt,font=\sffamily\scriptsize]
      (scenario) at (0,2.2) {scenario description:\enspace opening poses and geometry};
    \draw[ei edge,draw=eiCap] (scenario.north -| see) -- ([yshift=-0.17cm]see.south);
    \node[st,chg,font=\ttfamily\scriptsize] (seal) at (6.69,2.2) {seal};
    \node[st,chg,font=\ttfamily\scriptsize] (grasp) at (8.16,2.2) {grasp};
    \draw[eiCap,line width=0.45pt] (hold.south) -- (hold.south |- 0,2.46) -- (grasp.north |- 0,2.46) -- (grasp.north);
    \draw[eiCap,line width=0.45pt] (seal.north |- 0,2.46) -- (seal.north);

    \node[inner sep=0pt,anchor=south west] at (0,0.34) {\includegraphics[width=2.85cm,height=1.6cm]{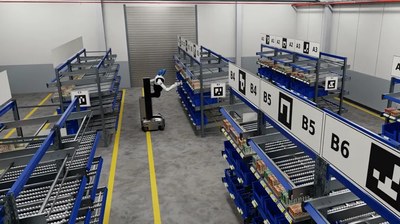}};
    \node[panel] at (0,0.06) {(a) new scenario};

    \newcommand{\eixferbed}[4][bed]{\draw[#1] (0,#2) -- (#3,#4);}
    \newcommand{\eixferload}[5]{\draw[load,shift={(0,#1)},rotate=#2] (#3,0) rectangle ++(#4,#5);}
    \begin{scope}[shift={(3.17,0.34)},x=0.66cm,y=0.66cm]
      \draw[black!45,line width=0.3pt] (-0.25,0) -- (3.95,0);
      \draw[post] (-0.025,0) -- (-0.025,1.992);
      \draw[post] (1.333,0) -- (1.333,1.992);
      \draw[post] (-0.025,1.992) -- (1.333,1.992);
      \eixferbed{0.2789}{1.333}{0.4092}
      \eixferbed[worked]{0.8231}{1.3277}{0.9733}
      \eixferbed[worked]{1.2945}{1.3312}{1.4138}
      \eixferbed{1.668}{1.2782}{1.7795}
      \eixferload{0.8231}{6.47}{0.06}{0.6}{0.22}
      \eixferload{1.2945}{5.13}{0.034}{0.2754}{0.153}
      \fill[opening] (0,0.8231) circle[radius=0.075cm];
      \fill[opening] (0,1.2945) circle[radius=0.075cm];
      \node[ei note,anchor=south] at (0.654,2.03) {known};
      \begin{scope}[shift={(1.86,0)}]
        \draw[post] (-0.025,0) -- (-0.025,2.421);
        \draw[post] (2.0801,0) -- (2.0801,2.421);
        \draw[post] (-0.025,2.421) -- (2.0801,2.421);
        \eixferbed{0.259}{2.0801}{0.441}
        \eixferbed[worked]{0.709}{2.0801}{0.891}
        \eixferbed[worked]{1.159}{2.0801}{1.341}
        \eixferbed{1.609}{2.0801}{1.791}
        \eixferbed{2.059}{2.0801}{2.241}
        \eixferload{0.709}{5.0}{0.002}{0.6}{0.22}
        \eixferload{1.159}{5.0}{0.002}{0.2754}{0.153}
        \fill[opening] (0,0.709) circle[radius=0.075cm];
        \fill[opening] (0,1.159) circle[radius=0.075cm];
      \end{scope}
    \end{scope}
    \node[panel] at (3.0,0.06) {(b) with a new asset};

    \node[inner sep=0pt,anchor=south west] at (6.0,0.34) {\includegraphics[width=1.38cm,height=1.6cm]{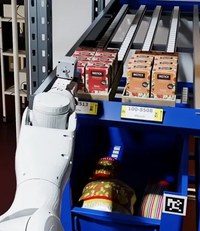}};
    \node[inner sep=0pt,anchor=south west] at (7.47,0.34) {\includegraphics[width=1.38cm,height=1.6cm]{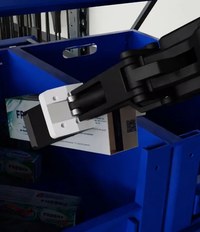}};
    \node[panel] at (6.0,0.06) {(c) another end effector};
  \end{tikzpicture}
  \caption{Transferring one skill: its statechart stays as is, and only the parts drawn with dashed lines change. (a,\,b)~For a new scenario, the skill reads a new scenario description. The scenario in~(a) is built from known assets; the one in~(b) contains a new asset, here a shelf, drawn to scale next to the known one, with dots at the openings the skill uses. (c)~For another end effector, only the child of the \emph{hold} state is replaced. All images are rendered in the twin.}
  \label{fig:exp-transfer}\vspace{-0.8em}
\end{figure}

\noindent\textbf{Transfer by local edits.}
Transferring a skill works like importing a code module: what we have to change depends on what is new, and the change is small and local (Fig.~\ref{fig:exp-transfer}).
For a new goal, we change nothing.
For a new scenario built from known assets, we do not change the skill: we only provide the description of the new scenario and change a few values in the configuration.
If the new scenario contains a new asset, we model this asset once and change at most a few parameters or a few lines of code.
For another end effector, we only replace the child of the \emph{hold} state: \emph{seal} for a suction cup, \emph{grasp} for a gripper.

The cost of scaling therefore grows with the sum of such small edits, not with the product of the number of scenarios and the number of tasks, and we measure it in changed lines of code, tokens used by the coding agent, and iterations.
A transferred skill keeps its pre-compiled planning, its noise tolerance, and both closed loops, because they are part of the skill and the statechart and do not depend on the scenario (Sec.~\ref{sec:exp-scalable}).
 \section{Experiments}\label{sec:eval}

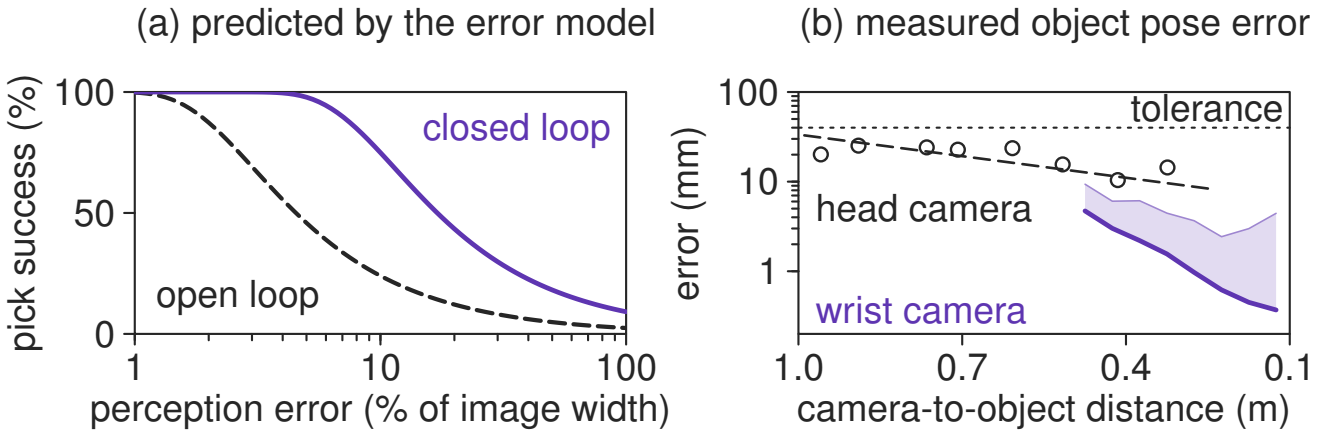
\begin{figure}[t]
  \centering
  \pgfplotsset{compat=1.17,
    einoise/.style={
      scale only axis,width=3.25cm,height=1.6cm,
      axis line style={draw=eiInk,line width=0.4pt},
      tick style={draw=eiInk,line width=0.4pt},
      major tick length=2pt,minor tick length=1.2pt,tick align=outside,tick pos=left,
      tick label style={font=\sffamily\scriptsize,text=eiInk,inner sep=1.5pt},
      label style={font=\sffamily\scriptsize,text=eiInk},
      title style={font=\sffamily\scriptsize,text=eiInk,at={(0,1)},anchor=south west,inner sep=0pt,yshift=3pt},
      xlabel style={yshift=2.5pt},ylabel style={yshift=-3pt},
      clip mode=individual,
    }}\begin{tikzpicture}[ei]
\begin{axis}[einoise,name=model,
        title={(a) predicted by the error model},
        xmode=log,xmin=1,xmax=100,ymin=0,ymax=100,
        xtick={1,10,100},xticklabels={1,10,100},
        ytick={0,50,100},yticklabels={0,50,100},
        xlabel={perception error (\% of image width)},
        ylabel={pick success (\%)}]
      \addplot[draw=eiInk,line width=0.8pt,dash pattern=on 3pt off 1.6pt] table[x=level_pct,y=open_pct]{figures/data/exp_noise_model.dat};
      \addplot[draw=eiCap,line width=0.9pt] table[x=level_pct,y=closed_pct]{figures/data/exp_noise_model.dat};
      \node[ei lbl,anchor=west] at (axis cs:1.15,15) {open loop};
      \node[ei lbl,anchor=east,text=eiCap] at (axis cs:92,84) {closed loop};
    \end{axis}
\begin{axis}[einoise,at={($(model.east)+(1.14cm,0)$)},anchor=west,
        title={(b) measured object pose error},
        ymode=log,x dir=reverse,xmin=0.1,xmax=1.0,ymin=0.2,ymax=100,
        xtick={1.0,0.7,0.4,0.1},xticklabels={1.0,0.7,0.4,0.1},
        ytick={1,10,100},yticklabels={1,10,100},
        xlabel={camera-to-object distance (m)},
        ylabel={error (mm)}]
\addplot[fill=eiCap!18,draw=none] table[x=range_m,y=error_mm]{figures/data/exp_noise_wrist_band.dat} -- cycle;
      \addplot[draw=eiCap!60,line width=0.3pt] table[x=range_m,y=p90_mm]{figures/data/exp_noise_wrist.dat};
      \addplot[draw=eiCap,line width=0.9pt] table[x=range_m,y=median_mm]{figures/data/exp_noise_wrist.dat};
\addplot[draw=eiInk,line width=0.5pt,dash pattern=on 3pt off 1.6pt,domain=0.25:1.0,samples=2] {33.5*x};
      \addplot[only marks,mark=o,mark size=1.3pt,draw=eiInk,fill=white,line width=0.45pt] table[x=range_m,y=along_mm]{figures/data/exp_noise_head.dat};
\draw[draw=eiInk,line width=0.4pt,dash pattern=on 0.6pt off 1.4pt] (axis cs:1.0,40) -- (axis cs:0.1,40);
      \node[ei lbl,anchor=south east] at (axis cs:0.1,40) {tolerance};
      \node[ei lbl,anchor=north west] at (axis cs:0.98,8.5) {head camera};
      \node[ei lbl,anchor=south west,text=eiCap] at (axis cs:0.98,0.22) {wrist camera};
    \end{axis}
  \end{tikzpicture}
  \caption{Closed-loop refinement tolerates the object pose tracker's error. (a)~Pick success rate predicted by a geometric error model versus the perception error (the tracker's error in the image): in open loop, the robot acts on the estimate from 0.63\,m; in closed loop, it re-estimates the object pose down to 0.17\,m. (b)~Measured object pose error as the camera approaches.}
  \label{fig:exp-noise}\vspace{-0.9em}
\end{figure}
\newcommand{\eisentenceframe}[2]{\node[inner sep=0pt,anchor=south west] at (#1) {\includegraphics[width=4.3cm,height=2.42cm]{figures/img/#2}};}
\begin{figure}[t]
  \centering
  \begin{tikzpicture}[ei,x=1cm,y=1cm]
    \tikzset{
      st/.style={ei state,font=\sffamily\scriptsize,inner xsep=2.6pt,text height=0.17cm,text depth=0.05cm,inner ysep=1pt},
      new/.style={st,draw=eiCap,line width=0.55pt,dash pattern=on 1.6pt off 1pt},
      grp/.style={draw=black!55,line width=0.4pt,rounded corners=2pt},
      grpname/.style={font=\sffamily\scriptsize,fill=white,inner xsep=1.5pt,inner ysep=0pt,anchor=west},
      doorstate/.style={fill=white,fill opacity=0.9,text opacity=1,inner xsep=2.5pt,inner ysep=1.5pt,font=\sffamily\scriptsize,anchor=south west},
    }
    \useasboundingbox (0,-0.12) rectangle (8.85,5.1);
\node[ei lbl,anchor=west] at (0,4.93) {\textbf{(a)} Agent alone};
    \node[ei lbl,anchor=west] at (4.55,4.93) {\textbf{(b)} After one sentence, 2 twin iterations};
    \eisentenceframe{0,2.33}{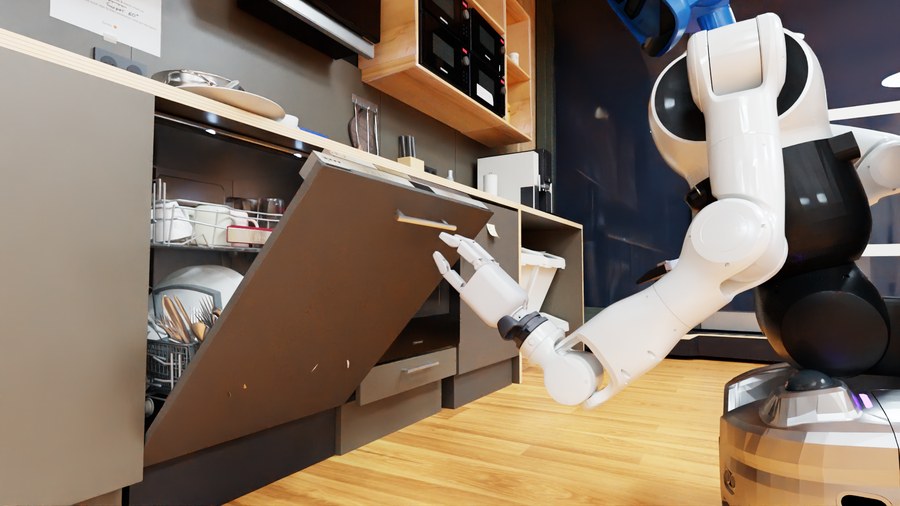}
    \eisentenceframe{4.55,2.33}{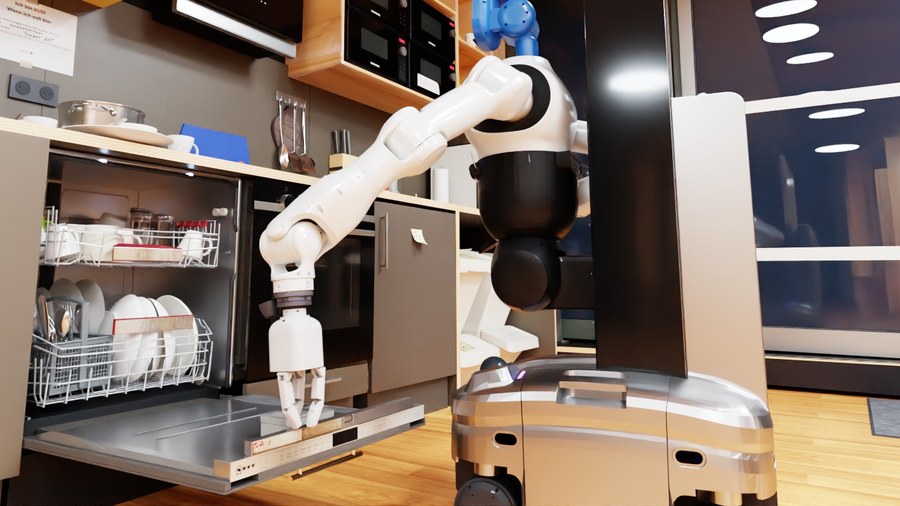}
\node[doorstate] at (0.05,2.38) {dishwasher stalls partly open, 43\textdegree{}};
    \node[doorstate] at (4.6,2.38) {dishwasher fully open};
\node[ei lbl,anchor=west] at (0,2.06) {\textbf{(c)} Taught by one sentence: no demonstration trajectories, no model training};
    \node[ei card,anchor=north west,text width=8.45cm,inner xsep=5pt,inner ysep=3.5pt,align=left] (said) at (0,1.84)
      {\textit{``Pull it as far as it goes, then take your hand out and press the door down the rest of the way.''}};
\node[inner sep=0pt,anchor=west] (before) at (0.14,0.3) {$\cdots$};
    \node[st,right=0.11 of before] (hold) {hold};
    \node[st,right=0.11 of hold] (pull) {pull};
    \node[st,right=0.11 of pull] (release) {release};
    \node[new,right=0.2 of release] (withdraw) {withdraw};
    \node[new,right=0.11 of withdraw] (lean) {lean};
    \node[new,right=0.11 of lean] (presson) {press on};
    \node[new,right=0.11 of presson] (press) {press};
    \node[st,right=0.2 of press] (retreat) {retreat};
    \foreach \a/\b in {before/hold,hold/pull,pull/release}{\draw[ei edge] (\a) -- (\b);}
    \foreach \a/\b in {release/withdraw,withdraw/lean,lean/presson,presson/press,press/retreat}{\draw[ei taught edge] (\a) -- (\b);}
    \draw[grp] (0,0.02) rectangle ([shift={(0.12,0.3)}]retreat.north east);
    \node[grpname] at ([shift={(0.06,0.3)}]before.north west |- hold.north) {{\rmfamily\textsc{Open}(dishwasher)}};
    \node[grpname,text=eiCap,anchor=center] at ([yshift=0.3cm]$(lean.north)!0.5!(presson.north)$) {added by the sentence in 2 twin iterations};
  \end{tikzpicture}
  \caption{One sentence of human guidance and 2 iterations in the twin teach a new skill, without demonstration trajectories or model training: (a)~with the atomic skill library alone, the pull on the door stalls; (b,\,c)~with the sentence, the agent adds four new states (dashed) and the door opens fully.}
  \label{fig:exp-sentence}\vspace{-0.9em}
\end{figure}
 
\newcommand{\eicyclecommanded}{(0.02,0.059) (0.06,0.214) (0.10,0.383) (0.14,0.566) (0.18,0.753) (0.22,0.921) (0.26,0.995) (0.30,0.990) (0.34,0.995) (0.38,0.994) (0.42,0.995) (0.46,0.995) (0.50,0.993) (0.54,0.982) (0.58,0.958) (0.62,0.951) (0.66,0.846) (0.70,0.677) (0.74,0.539) (0.78,0.411) (0.82,0.288) (0.86,0.200) (0.90,0.230) (0.94,0.333) (0.98,0.404) (1.02,0.448) (1.06,0.531) (1.10,0.576) (1.14,0.551) (1.18,0.512) (1.22,0.469) (1.26,0.432) (1.30,0.383) (1.34,0.343) (1.38,0.316) (1.42,0.260) (1.46,0.216) (1.50,0.177) (1.54,0.130) (1.58,0.087) (1.62,0.076) (1.66,0.081) (1.70,0.081) (1.74,0.081) (1.78,0.081) (1.82,0.082) (1.86,0.082) (1.90,0.082) (1.94,0.082) (1.98,0.082) (2.02,0.083) (2.06,0.083) (2.10,0.083) (2.14,0.083) (2.18,0.083) (2.22,0.083) (2.26,0.084) (2.30,0.084) (2.34,0.084) (2.38,0.084) (2.42,0.084) (2.46,0.084) (2.50,0.085) (2.54,0.074) (2.58,0.031) (2.62,0.000) (2.66,0.000) (2.70,0.000) (2.74,0.000) (2.78,0.000) (2.82,0.000) (2.86,0.000) (2.90,0.000) (2.94,0.000) (2.98,0.000) (3.02,0.000) (3.06,0.000) (3.15,0.000) (3.17,0.000) (3.20,0.025) (3.24,0.053) (3.27,0.186) (3.29,0.290) (3.31,0.388) (3.33,0.432) (3.35,0.432) (3.37,0.432) (3.39,0.432) (3.41,0.430) (3.43,0.430) (3.45,0.428) (3.47,0.426) (3.49,0.424) (3.51,0.424) (3.53,0.422) (3.55,0.420) (3.57,0.420) (3.59,0.420) (3.61,0.420) (3.63,0.420) (3.65,0.420) (3.67,0.418) (3.69,0.414) (3.71,0.410) (3.73,0.402) (3.75,0.386) (3.77,0.410) (3.79,0.472) (3.81,0.516) (3.83,0.508) (3.85,0.454) (3.87,0.406) (3.89,0.394) (3.91,0.376) (3.93,0.364) (3.95,0.366) (3.97,0.376) (3.99,0.378) (4.01,0.376) (4.03,0.372) (4.05,0.368) (4.07,0.366) (4.09,0.366) (4.11,0.364) (4.13,0.362) (4.15,0.360) (4.17,0.358) (4.19,0.356) (4.21,0.354) (4.23,0.350) (4.25,0.348) (4.27,0.346) (4.29,0.344) (4.31,0.342) (4.33,0.340) (4.35,0.336) (4.37,0.334) (4.39,0.332) (4.41,0.330) (4.43,0.326) (4.45,0.324) (4.47,0.322) (4.49,0.320) (4.51,0.316) (4.53,0.314) (4.55,0.312) (4.57,0.310) (4.59,0.306) (4.61,0.304) (4.63,0.302) (4.65,0.298) (4.67,0.296) (4.69,0.294) (4.71,0.290) (4.73,0.288) (4.75,0.284) (4.77,0.282) (4.79,0.280) (4.81,0.276) (4.83,0.274) (4.85,0.270) (4.87,0.268) (4.89,0.258) (4.91,0.238) (4.93,0.266) (4.95,0.348) (4.97,0.466) (4.99,0.564) (5.01,0.606) (5.03,0.596) (5.05,0.528) (5.07,0.416) (5.09,0.300) (5.11,0.216) (5.13,0.176) (5.15,0.157) (5.17,0.139) (5.19,0.127) (5.21,0.120) (5.23,0.116) (5.25,0.114) (5.27,0.101) (5.29,0.076) (5.33,0.067) (5.37,0.070) (5.41,0.089) (5.45,0.136) (5.49,0.194) (5.53,0.239) (5.57,0.253) (5.61,0.245) (5.65,0.241) (5.69,0.228) (5.73,0.218) (5.77,0.250) (5.81,0.301) (5.85,0.305) (5.89,0.271) (5.93,0.270) (5.97,0.324) (6.01,0.347) (6.05,0.348) (6.09,0.335) (6.13,0.353) (6.17,0.384) (6.21,0.402) (6.25,0.422) (6.29,0.470) (6.33,0.544) (6.37,0.623) (6.41,0.703) (6.45,0.781) (6.49,0.860) (6.53,0.932) (6.57,0.978) (6.61,0.994) (6.65,0.994) (6.69,0.995) (6.73,0.995) (6.77,0.994) (6.81,0.994) (6.85,0.978) (6.89,0.931) (6.93,0.858) (6.97,0.779) (7.01,0.700) (7.05,0.620) (7.09,0.541) (7.13,0.462) (7.17,0.382) (7.21,0.310) (7.25,0.258) (7.29,0.278) (7.33,0.315) (7.37,0.296) (7.41,0.281) (7.45,0.299) (7.49,0.343) (7.53,0.408) (7.57,0.494) (7.61,0.595) (7.65,0.700) (7.69,0.803) (7.73,0.891) (7.77,0.954) (7.81,0.987) (7.85,0.995) (7.89,0.994) (7.93,0.995) (7.97,0.995) (8.01,0.995) (8.05,0.995) (8.09,0.995) (8.13,0.994) (8.17,0.994) (8.21,0.980) (8.25,0.861) (8.29,0.666) (8.33,0.602) (8.37,0.662) (8.41,0.683) (8.45,0.831) (8.49,0.979) (8.53,0.977) (8.57,0.884) (8.61,0.704) (8.65,0.494) (8.69,0.296) (8.73,0.116) (8.77,0.000) (8.81,0.000) (8.85,0.000) (8.89,0.000) (8.93,0.000) (8.97,0.000) (8.99,0.124) (9.03,0.301) (9.07,0.475) (9.11,0.594) (9.15,0.602) (9.19,0.583) (9.23,0.639) (9.27,0.739) (9.31,0.849) (9.35,0.933) (9.39,0.989) (9.43,0.994) (9.47,0.995) (9.51,0.994) (9.55,0.995) (9.59,0.994) (9.63,0.994) (9.67,0.992) (9.71,0.995) (9.75,0.980) (9.79,0.935) (9.83,0.858) (9.87,0.756) (9.91,0.646) (9.95,0.541) (9.99,0.443) (10.03,0.349) (10.07,0.261) (10.11,0.181) (10.15,0.108) (10.19,0.043) (10.23,0.006) (10.27,0.000) (10.31,0.000)}
\newcommand{\eicyclemeasured}{(0.02,0.045) (0.06,0.183) (0.10,0.372) (0.14,0.558) (0.18,0.742) (0.22,0.901) (0.26,0.987) (0.30,1.006) (0.34,1.007) (0.38,1.006) (0.42,1.003) (0.46,0.999) (0.50,0.994) (0.54,0.982) (0.58,0.969) (0.62,0.938) (0.66,0.841) (0.70,0.689) (0.74,0.535) (0.78,0.403) (0.82,0.287) (0.86,0.196) (0.90,0.222) (0.94,0.333) (0.98,0.407) (1.02,0.455) (1.06,0.519) (1.10,0.576) (1.14,0.568) (1.18,0.520) (1.22,0.471) (1.26,0.429) (1.30,0.377) (1.34,0.335) (1.38,0.306) (1.42,0.261) (1.46,0.212) (1.50,0.174) (1.54,0.132) (1.58,0.092) (1.62,0.075) (1.66,0.077) (1.70,0.080) (1.74,0.078) (1.78,0.079) (1.82,0.086) (1.86,0.094) (1.90,0.093) (1.94,0.093) (1.98,0.090) (2.02,0.083) (2.06,0.083) (2.10,0.086) (2.14,0.085) (2.18,0.083) (2.22,0.082) (2.26,0.080) (2.30,0.083) (2.34,0.088) (2.38,0.086) (2.42,0.085) (2.46,0.087) (2.50,0.083) (2.54,0.070) (2.58,0.037) (2.62,0.006) (2.66,0.001) (2.70,0.000) (2.74,0.001) (2.78,0.002) (2.82,0.002) (2.86,0.003) (2.90,0.006) (2.94,0.008) (2.98,0.008) (3.02,0.007) (3.06,0.005) (3.15,0.005) (3.17,0.004) (3.20,0.026) (3.24,0.054) (3.27,0.186) (3.29,0.282) (3.31,0.372) (3.33,0.428) (3.35,0.442) (3.37,0.436) (3.39,0.432) (3.41,0.428) (3.43,0.422) (3.45,0.426) (3.47,0.430) (3.49,0.424) (3.51,0.424) (3.53,0.422) (3.55,0.420) (3.57,0.420) (3.59,0.420) (3.61,0.420) (3.63,0.420) (3.65,0.420) (3.67,0.416) (3.69,0.416) (3.71,0.412) (3.73,0.400) (3.75,0.394) (3.77,0.410) (3.79,0.460) (3.81,0.506) (3.83,0.508) (3.85,0.472) (3.87,0.420) (3.89,0.384) (3.91,0.370) (3.93,0.362) (3.95,0.364) (3.97,0.374) (3.99,0.382) (4.01,0.378) (4.03,0.374) (4.05,0.370) (4.07,0.366) (4.09,0.366) (4.11,0.362) (4.13,0.362) (4.15,0.364) (4.17,0.358) (4.19,0.356) (4.21,0.354) (4.23,0.350) (4.25,0.348) (4.27,0.346) (4.29,0.346) (4.31,0.342) (4.33,0.338) (4.35,0.336) (4.37,0.334) (4.39,0.332) (4.41,0.330) (4.43,0.328) (4.45,0.324) (4.47,0.322) (4.49,0.320) (4.51,0.316) (4.53,0.314) (4.55,0.312) (4.57,0.308) (4.59,0.306) (4.61,0.304) (4.63,0.302) (4.65,0.298) (4.67,0.296) (4.69,0.294) (4.71,0.290) (4.73,0.288) (4.75,0.284) (4.77,0.282) (4.79,0.280) (4.81,0.276) (4.83,0.274) (4.85,0.270) (4.87,0.266) (4.89,0.256) (4.91,0.248) (4.93,0.270) (4.95,0.344) (4.97,0.450) (4.99,0.548) (5.01,0.606) (5.03,0.610) (5.05,0.546) (5.07,0.426) (5.09,0.292) (5.11,0.204) (5.13,0.172) (5.15,0.159) (5.17,0.144) (5.19,0.130) (5.21,0.121) (5.23,0.116) (5.25,0.111) (5.27,0.099) (5.29,0.077) (5.33,0.069) (5.37,0.072) (5.41,0.088) (5.45,0.138) (5.49,0.191) (5.53,0.231) (5.57,0.250) (5.61,0.248) (5.65,0.237) (5.69,0.225) (5.73,0.225) (5.77,0.249) (5.81,0.287) (5.85,0.302) (5.89,0.283) (5.93,0.276) (5.97,0.317) (6.01,0.342) (6.05,0.345) (6.09,0.333) (6.13,0.349) (6.17,0.383) (6.21,0.408) (6.25,0.429) (6.29,0.462) (6.33,0.519) (6.37,0.592) (6.41,0.671) (6.45,0.751) (6.49,0.828) (6.53,0.903) (6.57,0.966) (6.61,1.010) (6.65,1.034) (6.69,1.043) (6.73,1.042) (6.77,1.037) (6.81,1.028) (6.85,1.012) (6.89,0.981) (6.93,0.926) (6.97,0.844) (7.01,0.744) (7.05,0.629) (7.09,0.510) (7.13,0.392) (7.17,0.290) (7.21,0.253) (7.25,0.247) (7.29,0.274) (7.33,0.306) (7.37,0.305) (7.41,0.292) (7.45,0.300) (7.49,0.340) (7.53,0.406) (7.57,0.490) (7.61,0.592) (7.65,0.695) (7.69,0.804) (7.73,0.900) (7.77,0.957) (7.81,0.991) (7.85,1.000) (7.89,0.994) (7.93,0.993) (7.97,0.991) (8.01,0.985) (8.05,0.979) (8.09,0.977) (8.13,0.978) (8.17,0.983) (8.21,0.967) (8.25,0.859) (8.29,0.695) (8.33,0.617) (8.37,0.646) (8.41,0.708) (8.45,0.825) (8.49,0.956) (8.53,0.978) (8.57,0.881) (8.61,0.713) (8.65,0.506) (8.69,0.302) (8.73,0.124) (8.77,0.021) (8.81,0.003) (8.85,0.004) (8.89,0.003) (8.93,0.005) (8.97,0.004) (8.99,0.122) (9.03,0.294) (9.07,0.465) (9.11,0.575) (9.15,0.600) (9.19,0.595) (9.23,0.639) (9.27,0.733) (9.31,0.839) (9.35,0.930) (9.39,0.985) (9.43,0.999) (9.47,0.998) (9.51,0.998) (9.55,0.997) (9.59,0.995) (9.63,0.993) (9.67,0.992) (9.71,0.991) (9.75,0.978) (9.79,0.937) (9.83,0.862) (9.87,0.763) (9.91,0.651) (9.95,0.540) (9.99,0.436) (10.03,0.339) (10.07,0.252) (10.11,0.174) (10.15,0.105) (10.19,0.054) (10.23,0.020) (10.27,0.005) (10.31,0.002)}
\newcommand{\eicycletool}{(0.02,0.011) (0.06,0.053) (0.10,0.127) (0.14,0.205) (0.18,0.294) (0.22,0.379) (0.26,0.452) (0.30,0.484) (0.34,0.491) (0.38,0.498) (0.42,0.501) (0.46,0.502) (0.50,0.504) (0.54,0.508) (0.58,0.503) (0.62,0.506) (0.66,0.450) (0.70,0.375) (0.74,0.298) (0.78,0.247) (0.82,0.207) (0.86,0.169) (0.90,0.156) (0.94,0.176) (0.98,0.171) (1.02,0.177) (1.06,0.233) (1.10,0.246) (1.14,0.230) (1.18,0.209) (1.22,0.184) (1.26,0.168) (1.30,0.139) (1.34,0.125) (1.38,0.114) (1.42,0.101) (1.46,0.084) (1.50,0.067) (1.54,0.049) (1.58,0.032) (1.62,0.026) (1.66,0.028) (1.70,0.030) (1.74,0.029) (1.78,0.029) (1.82,0.032) (1.86,0.035) (1.90,0.035) (1.94,0.034) (1.98,0.032) (2.02,0.030) (2.06,0.030) (2.10,0.031) (2.14,0.030) (2.18,0.030) (2.22,0.029) (2.26,0.028) (2.30,0.029) (2.34,0.030) (2.38,0.030) (2.42,0.030) (2.46,0.031) (2.50,0.029) (2.54,0.025) (2.58,0.014) (2.62,0.001) (2.66,0.001) (2.70,0.001) (2.74,0.000) (2.78,0.002) (2.82,0.003) (2.86,0.002) (2.90,0.007) (2.94,0.010) (2.98,0.009) (3.02,0.011) (3.06,0.009) (3.15,0.003) (3.17,0.004) (3.20,0.005) (3.24,0.011) (3.27,0.036) (3.29,0.054) (3.31,0.082) (3.33,0.096) (3.35,0.094) (3.37,0.082) (3.39,0.074) (3.41,0.068) (3.43,0.064) (3.45,0.066) (3.47,0.076) (3.49,0.080) (3.51,0.080) (3.53,0.076) (3.55,0.078) (3.57,0.080) (3.59,0.078) (3.61,0.086) (3.63,0.086) (3.65,0.072) (3.67,0.072) (3.69,0.074) (3.71,0.076) (3.73,0.076) (3.75,0.072) (3.77,0.076) (3.79,0.090) (3.81,0.104) (3.83,0.114) (3.85,0.108) (3.87,0.086) (3.89,0.068) (3.91,0.068) (3.93,0.074) (3.95,0.080) (3.97,0.080) (3.99,0.084) (4.01,0.078) (4.03,0.078) (4.05,0.080) (4.07,0.080) (4.09,0.080) (4.11,0.080) (4.13,0.078) (4.15,0.076) (4.17,0.080) (4.19,0.080) (4.21,0.080) (4.23,0.082) (4.25,0.078) (4.27,0.076) (4.29,0.076) (4.31,0.080) (4.33,0.082) (4.35,0.080) (4.37,0.080) (4.39,0.080) (4.41,0.076) (4.43,0.080) (4.45,0.080) (4.47,0.080) (4.49,0.080) (4.51,0.080) (4.53,0.080) (4.55,0.080) (4.57,0.076) (4.59,0.078) (4.61,0.080) (4.63,0.082) (4.65,0.080) (4.67,0.078) (4.69,0.080) (4.71,0.080) (4.73,0.078) (4.75,0.080) (4.77,0.078) (4.79,0.080) (4.81,0.082) (4.83,0.080) (4.85,0.078) (4.87,0.078) (4.89,0.076) (4.91,0.074) (4.93,0.080) (4.95,0.106) (4.97,0.148) (4.99,0.188) (5.01,0.210) (5.03,0.216) (5.05,0.194) (5.07,0.160) (5.09,0.116) (5.11,0.086) (5.13,0.074) (5.15,0.066) (5.17,0.059) (5.19,0.055) (5.21,0.055) (5.23,0.056) (5.25,0.053) (5.27,0.050) (5.29,0.042) (5.33,0.040) (5.37,0.045) (5.41,0.063) (5.45,0.097) (5.49,0.136) (5.53,0.168) (5.57,0.175) (5.61,0.162) (5.65,0.151) (5.69,0.140) (5.73,0.139) (5.77,0.154) (5.81,0.191) (5.85,0.208) (5.89,0.214) (5.93,0.217) (5.97,0.254) (6.01,0.278) (6.05,0.292) (6.09,0.304) (6.13,0.294) (6.17,0.277) (6.21,0.257) (6.25,0.240) (6.29,0.243) (6.33,0.264) (6.37,0.289) (6.41,0.318) (6.45,0.345) (6.49,0.349) (6.53,0.348) (6.57,0.366) (6.61,0.362) (6.65,0.362) (6.69,0.351) (6.73,0.346) (6.77,0.343) (6.81,0.333) (6.85,0.328) (6.89,0.323) (6.93,0.314) (6.97,0.291) (7.01,0.266) (7.05,0.242) (7.09,0.217) (7.13,0.190) (7.17,0.166) (7.21,0.143) (7.25,0.131) (7.29,0.138) (7.33,0.153) (7.37,0.145) (7.41,0.142) (7.45,0.143) (7.49,0.160) (7.53,0.190) (7.57,0.225) (7.61,0.268) (7.65,0.311) (7.69,0.355) (7.73,0.383) (7.77,0.399) (7.81,0.401) (7.85,0.390) (7.89,0.371) (7.93,0.348) (7.97,0.334) (8.01,0.311) (8.05,0.290) (8.09,0.273) (8.13,0.258) (8.17,0.244) (8.21,0.231) (8.25,0.202) (8.29,0.157) (8.33,0.136) (8.37,0.141) (8.41,0.140) (8.45,0.148) (8.49,0.158) (8.53,0.142) (8.57,0.115) (8.61,0.085) (8.65,0.056) (8.69,0.032) (8.73,0.013) (8.77,0.002) (8.81,0.003) (8.85,0.005) (8.89,0.003) (8.93,0.004) (8.97,0.003) (8.99,0.022) (9.03,0.041) (9.07,0.063) (9.11,0.083) (9.15,0.090) (9.19,0.095) (9.23,0.109) (9.27,0.132) (9.31,0.166) (9.35,0.195) (9.39,0.223) (9.43,0.241) (9.47,0.258) (9.51,0.274) (9.55,0.289) (9.59,0.304) (9.63,0.320) (9.67,0.336) (9.71,0.353) (9.75,0.366) (9.79,0.369) (9.83,0.356) (9.87,0.328) (9.91,0.291) (9.95,0.248) (9.99,0.199) (10.03,0.153) (10.07,0.114) (10.11,0.081) (10.15,0.052) (10.19,0.026) (10.23,0.008) (10.27,0.002) (10.31,0.001)}
\newcommand{\eicyclephases}{reach/0.00/1.06,enter/1.06/1.88,hold/1.88/3.26,extract/3.26/5.29,carry/5.29/7.29,insert/7.29/8.85,release/8.85/9.01,retreat/9.01/10.35}
\newcommand{\eicyclewaitfrom}{2.60}
\newcommand{\eicyclewaitto}{3.20}
\newcommand{\eicyclewait}{0.6}
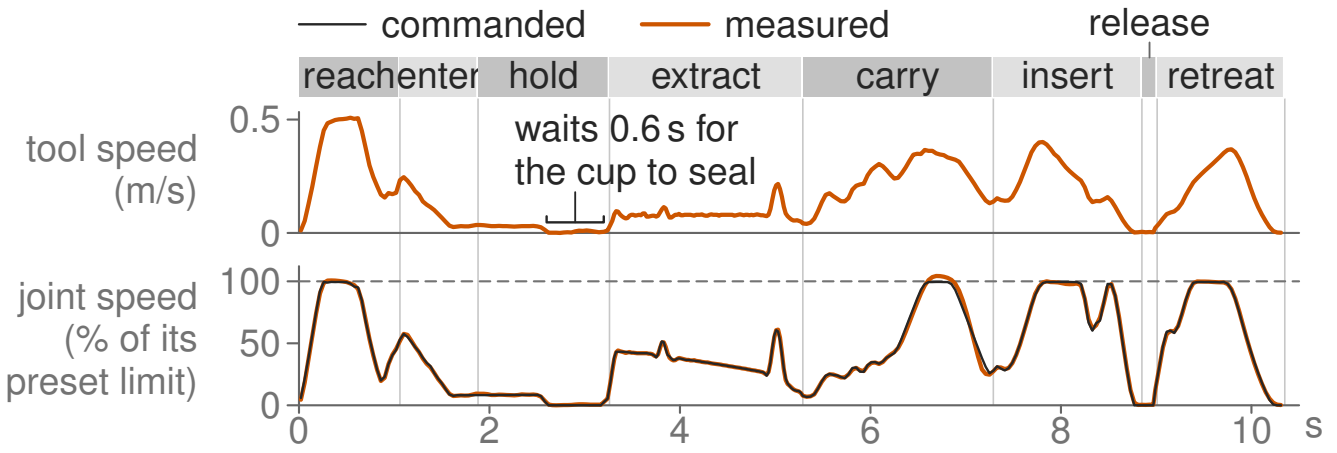
\begin{figure}[t]
  \centering
  \begin{tikzpicture}[ei,x=0.63cm,y=1cm]
    \foreach \name/\a/\b [count=\k] in \eicyclephases {
      \pgfmathtruncatemacro{\shade}{mod(\k,2)==0 ? 12 : 24}
      \fill[black!\shade] (\a,2.04) rectangle (\b,2.3);
      \draw[black!22,line width=0.3pt] (\b,0) -- (\b,2.04);
      \draw[white,line width=0.7pt] (\b,2.04) -- (\b,2.3);
      \pgfmathparse{(\b-\a)<0.5 ? 1 : 0}
      \ifnum\pgfmathresult=1
        \draw[black!60,line width=0.35pt] ({(\a+\b)/2},2.3) -- ({(\a+\b)/2},2.4);
        \node[inner sep=0pt,anchor=base] at ({(\a+\b)/2},2.45) {\name};
      \else
        \node[inner sep=0pt,anchor=base] at ({(\a+\b)/2},2.1) {\name};
      \fi
    }
    \draw[eiInk,line width=0.45pt] (0,2.52) -- (0.7,2.52); \node[ei lbl,anchor=west] at (0.8,2.52) {commanded};
    \draw[eiReal,line width=0.8pt] (3.6,2.52) -- (4.3,2.52); \node[ei lbl,anchor=west] at (4.4,2.52) {measured};
    \begin{scope}[yshift=1.14cm]
      \draw[black!60,line width=0.4pt] (0,0) -- (10.5,0);
      \draw[black!60,line width=0.4pt] (0,0) -- (0,0.8);
      \foreach \yv/\yl in {0/0,0.75/0.5}{\draw[black!60,line width=0.4pt] (-0.12,\yv) -- (0,\yv);\node[ei note,anchor=east] at (-0.18,\yv) {\yl};}
      \node[ei note,anchor=east,align=right] at (-1.05,0.4) {tool speed\\(m/s)};
      \begin{scope}[y=1.5cm]
        \draw[eiReal,line width=0.8pt,line join=round] plot coordinates {\eicycletool};
      \end{scope}
      \draw[eiInk,line width=0.45pt] (\eicyclewaitfrom,0.11) -- (\eicyclewaitfrom,0.07) -- (\eicyclewaitto,0.07) -- (\eicyclewaitto,0.11);
      \draw[eiInk,line width=0.35pt] ({(\eicyclewaitfrom+\eicyclewaitto)/2},0.07) -- ({(\eicyclewaitfrom+\eicyclewaitto)/2},0.27);
      \node[ei lbl,anchor=west,align=left] at (2.2,0.53) {waits \eicyclewait\,s for\\the cup to seal};
    \end{scope}
    \draw[black!60,line width=0.4pt] (0,0) -- (10.5,0);
    \draw[black!60,line width=0.4pt] (0,0) -- (0,0.92);
    \foreach \yv/\yl in {0/0,0.41/50,0.82/100}{\draw[black!60,line width=0.4pt] (-0.12,\yv) -- (0,\yv);\node[ei note,anchor=east] at (-0.18,\yv) {\yl};}
    \node[ei note,anchor=east,align=right] at (-1.05,0.42) {joint speed\\(\% of its\\preset limit)};
    \draw[black!55,line width=0.4pt,dash pattern=on 2pt off 1.4pt] (0,0.82) -- (10.5,0.82);
    \begin{scope}[y=0.82cm]
      \draw[eiReal,line width=0.8pt,line join=round] plot coordinates {\eicyclemeasured};
      \draw[eiInk,line width=0.45pt,line join=round] plot coordinates {\eicyclecommanded};
    \end{scope}
    \foreach \xv in {0,2,...,10}{\draw[black!60,line width=0.4pt] (\xv,-0.05) -- (\xv,0);\node[ei note,anchor=north] at (\xv,-0.07) {\xv};}
    \node[ei note,anchor=north west] at (10.55,-0.07) {s};
  \end{tikzpicture}
  \caption{One pick-and-place on the real robot, compared with its preset speed limits. Top: the eight phases. Middle: measured tool speed; during the trip, the arm stops only while the suction cup seals and releases. Bottom: commanded and measured speed of the joint closest to its preset speed limit, as a fraction of that limit.}
  \label{fig:exp-cycle}\vspace{-0.8em}
\end{figure}

We evaluate the three properties in the order of Sec.~\ref{sec:properties}, and then the whole system end to end.
We use two tasks (Fig.~\ref{fig:teaser}): shelf pick-and-place, in which a real mobile manipulator picks boxes from the lanes of a flow rack and places them into baskets, and table setting in a kitchen twin.

\subsection{Real-Time}\label{sec:exp-real-time}

\noindent\textbf{One program for every goal.}
One pre-compiled program (Algorithm~\ref{alg:pickplace}) serves every lane and basket of the flow rack.
We only change the goal $(\ell,b)$: the program plans the motion for all 21 goals without any change to its code, and the real robot executes these motions (Fig.~\ref{fig:goals}).

\noindent\textbf{Continuous pick-and-place.}
The robot picks and places continuously and fully autonomously at 240 pick-and-places per hour.
Each pick-and-place takes 15\,s, and the only pause before the next one is the time to look and plan, which is under 1\,s (Fig.~\ref{fig:teaser}b).
During a trip, the arm stops only while the suction cup seals (0.6\,s) and while it releases the object (Fig.~\ref{fig:exp-cycle}).

\noindent\textbf{Execution at the preset limits.}
The throughput is therefore bounded by the preset speed limits, not by planning.
In free motion (reach, carry, and retreat), the joint that is closest to its preset speed limit is commanded at up to 99.5\% of that limit, and the measured speed tracks the command within 0.02\,rad/s RMS.
With the limits set to a conservative 30\% of their preset values, the same pick-and-place would take 46\,s.

\noindent\textbf{A new goal does not interrupt execution.}
Over 111 recorded requests, planning the whole trip takes a median of 0.4\,s.
Planning each phase separately takes 1.7\,s, and an online vision-language agent takes about 25\,s per query~\cite{han2026compass}.

\subsection{Closed-Loop}\label{sec:exp-closed-loop}

\noindent\textbf{Inner loop.}
On real recordings, the object pose error in millimeters becomes smaller as the camera gets closer to the object (Fig.~\ref{fig:exp-noise}b): for the head camera, the error along the line of sight is about 3.4\% of the distance.
To quantify how much closed-loop refinement helps, we use a geometric error model in which the perception error is a fixed fraction of the image width (Fig.~\ref{fig:exp-noise}a).
In open loop, the robot uses the object pose that it estimates at the start of the approach, from 0.63\,m away.
In closed loop, it re-estimates the object pose from the wrist camera every 0.1\,s until it is 0.17\,m away.
At 5\%, 10\%, and 20\% perception error, the model predicts that a pick ends within the 40\,mm tolerance in 98\%, 75\%, and 43\% of the attempts in closed loop, but only in 46\%, 24\%, and 12\% in open loop; above 50\%, both fail.
Closed-loop refinement therefore makes a pick robust to about four times as much perception error.

We also test the refinement directly.
In the twin, over 30 approaches that start with an error of 30\,mm, the final error is within 1.7\,mm with closed-loop refinement and remains 30\,mm in open loop.
On the real robot, the skill refined its motion 85 times during the approach of a single pick.

\noindent\textbf{Outer loop.}
In one fully autonomous execution on the real robot, three things went wrong: the base started out of range, the carry path was blocked, and the plan became invalid.
Each time, the statechart entered the corresponding recovery branch: the robot repositioned its base, backed out along its path, and replanned.
It still placed the box, 88\,s after the request.

\subsection{Scalable}\label{sec:exp-scalable}

\noindent\textbf{From a sim-to-real failure to a taught fix.}
Restocking a flow rack is one example of the whole pipeline: the robot failed on the real shelf, we reproduced the failure in the twin, and we taught the fix once.
In the twin, the robot could initially push a box into its lane with one hand, because the paper tray under the boxes was modeled as fixed.
On the real shelf, the tray rolled into the lane together with the box, and the placement failed.
After we fitted the rolling resistance of the lane to one recording, the twin reproduced the failure.
We then gave the coding agent four photos of a person restocking with two hands, and the agent turned them into a sub-statechart with four states (brace, push, withdraw, release).
This took 2 iterations in the twin, 2 human corrections, 55k tokens, and 50 changed lines of code, and the planner was not edited.
The number of unplanned contacts dropped from 115 to 0, and the placement offset from 32.2\,mm to 14.5\,mm.
The same program also restocked three more lanes as is.

\noindent\textbf{One sentence, one more recovery branch.}
To recover a dropped box, one sentence was enough: ``If a box drops, you need to reach down and pick it up from the floor, then carry on.''
Adding this recovery branch took 2 iterations in the twin, 25k tokens, and 44 changed lines of code; the rest of the program did not change.

\noindent\textbf{One sentence, one new skill.}
To open the dishwasher, the coding agent first used only the atomic skill library: the robot held the handle and pulled the door open around its hinge.
This pull stalled at 43$^\circ$, because pulling further would have forced the arm into an awkward posture, and more iterations did not get the door fully open (Fig.~\ref{fig:exp-sentence}a).
A person then gave one sentence of guidance (Fig.~\ref{fig:exp-sentence}c).
After 2 iterations in the twin, the statechart had four new states following the pull, and the door opened fully (Fig.~\ref{fig:exp-sentence}b).
The pull itself, the planner, and all other skills did not change.
Teaching this new skill took 300k tokens and 280 changed lines of code, with no demonstration trajectories and no model training.

\noindent\textbf{Photos versus words.}
The more direct the guidance, the fewer tokens the agent needs before its first success.
We compared three ways of teaching a slanted reach into a narrow basket, each in five sessions with a budget of 1.5M tokens per session (Fig.~\ref{fig:exp-photos}).
With three photos of a hand and seven sentences, the agent succeeded in all five sessions, using about 40k tokens and 70 changed lines of code.
With the sentences alone, it succeeded in two of the five sessions, using about 750k tokens and 650 changed lines of code.
With no guidance, it never succeeded within the budget.
A photo shows the whole posture at once, while a sentence describes only part of it and can be misunderstood: without the photos, the object hits the rim of the basket, or the forearm presses the rail above it.

\noindent\textbf{Transfer to new scenarios and end effectors.}
In each of the following transfers, only one part of the system changes (Sec.~\ref{sec:scalable}, Fig.~\ref{fig:exp-transfer}).
The first new scenario is built from known assets: a generated warehouse with 18 copies of the lab shelf in three rows.
We only changed three values in the configuration; the coding agent was not needed, so no tokens were used and no lines of code changed.
We tested eight of the shelves in the twin, and at all eight the robot placed the box into its basket.

The second new scenario contains a new asset: a shelf that is taller and has longer lanes.
The code and the parameters of the skill itself did not change.
The coding agent needed 4 iterations and 743k tokens; it added 33 lines and removed 9 in the planner core that all skills share.
The skill then succeeded in 8 of 10 scenarios in the twin.

For another end effector, we replaced the suction cup with a parallel-jaw gripper.
This required changing one line of configuration, because only the child of the \emph{hold} state is different.
The gripper version executed the skill for all 21 goals in the twin.

\noindent\textbf{Atomic skill library.}
The atomic skill library makes adding a new task inexpensive.
Before we had the library, eleven tasks required 191 versions over six weeks, and one of these tasks alone required 17 versions over four weeks.
With the library, the definition of a new long-horizon task has 45 lines and is written in one iteration within minutes.

\subsection{End to End: Setting a Table}\label{sec:exp-case}

In the kitchen twin, the robot empties a full dishwasher and sets a table (Fig.~\ref{fig:teaser}d).
It opens the door, pulls out the lower rack, puts nine plates on a shelf, and sets the table for two people, each with a plate, a fork, and a knife; it then pushes the rack back in and closes the door.

The coding agent turns a one-page guidebook for this task into a list of 19 subtasks, which reuse 35 atomic skills from the library.
All 19 subtasks are loaded as a single statechart with about 580 states and 1,300 transitions across 9 levels, including the recovery branches.

The whole task takes 9.7\,min end to end.
It includes 15 trips in which the robot picks an object, navigates, and places it, each taking about 34\,s.
At the lowest level, each trip consists of the same atomic skills that the robot uses in shelf pick-and-place, and the pause to look and plan is again under 1\,s.
Three things go wrong during the execution: a fork slides off its plate, a person blocks the path, and a knife pick fails.
For each of them, the statechart enters a recovery branch (recover, yield, and retry), and together they add 30\,s.

\section{Related Work}\label{sec:related}

\noindent\textbf{Learned policies.}
Vision-language-action policies~\cite{zitkovich2023rt2,kim2024openvla,black2024pi0,intelligence2025pi05,nvidia2025gr00t} and world action models~\cite{kim2026cosmos,ye2026world} learn to map images and language to actions from robot data~\cite{khazatsky2024droid}, and imitation learning typically needs many teleoperated demonstrations per task~\cite{chi2023diffusion,black2024pi0}.
Their behavior is encoded in network weights, so adapting them to a new task or scenario usually requires new robot data and training.
We write the behavior as code, replicate the scenario in a digital twin, and guide a coding agent with a few photos or a sentence instead of demonstrations.

\noindent\textbf{Language models and code.}
LLMs can select among given skills~\cite{ichter2022saycan}, compose value maps for motion planning~\cite{huang2023voxposer}, or write the policy as code~\cite{liang2023code,singh2023progprompt}, and coding agents are now applied to manipulation~\cite{fu2026capx,bagherieh2026agentic}.
When the model is queried during execution, the robot waits and pays for every inference.
Other work therefore has an agent write and improve the code offline, in some cases in a self-improvement loop~\cite{hu2026embodied,wang2026sear}, and executes it without the model~\cite{merler2026coding,sun2026reset,wei2026acecap,elmaaroufi2026rho}.
We follow this offline approach and add what deployment needs: skills that cover a whole goal domain, one structure for tasks and their failures, and a physics-aligned twin in which we verify both.

\noindent\textbf{Task structure and planning.}
Statecharts~\cite{harel1987statecharts}, hierarchical state machines~\cite{bohren2010smach,schillinger2016human}, and behavior trees~\cite{colledanchise2018behavior,iovino2022survey} are established ways to structure robot behavior.
We use a nested statechart with node contracts~\cite{meyer1992applying}, written by a coding agent, for long-horizon tasks, failure recovery branches, and atomic skills.
Task and motion planning~\cite{kaelbling2011hierarchical,garrett2020pddlstream,garrett2021integrated} searches over symbolic and geometric choices for each request, whereas generalized planning~\cite{srivastava2011new,silver2024generalized} and parameterized skills~\cite{dasilva2012learning} compute one solution for a whole class of problems; our pre-compiled skills generalize over goals in this sense.

\noindent\textbf{Real2Sim2Real.}
Domain randomization~\cite{tobin2017domain,peng2018sim}, randomization fitted to real data~\cite{chebotar2019closing}, and system identification~\cite{memmel2024asid} reduce the sim-to-real gap for learned policies, and real2sim2real pipelines reconstruct a real scene in simulation to train more robust policies~\cite{torne2024reconciling}.
We instead use the twin to verify the same program that we then deploy; this requires aligning the whole command-to-joint chain, not only the contact physics.

\section{Conclusion}\label{sec:conclusion}

Explicit intelligence represents every robot task as one nested statechart of interpretable programs.
We build the statechart from a shared atomic skill library, verify it in a real2sim2real proving ground, and deploy it on the real robot as is.
Explicit intelligence is efficient and real-time: a pre-compiled skill plans in under 1\,s for any goal in its goal domain, with no LLM inference when planning and acting, and executes at the preset limits of the robot.
It is closed-loop, safe, and deployable in the real world: an inner loop tolerates state estimation error and refines the planned motion; for failures during long-horizon tasks, an outer loop reports deviations and the statechart enters a failure recovery branch, so the robot never acts outside its statechart.
It is scalable: for a new failure or a new task, we only need to teach it once, with a few photos or a sentence and 2--20 iterations in the twin, and a skill transfers to new scenarios and end effectors with small, local edits to code or parameters.
All of this is possible because everything is explicit: the scenario and the robot's command-to-joint chain are identified and represented in the digital twin, and the policy is code that people and coding agents can interpret, edit, and verify.

\noindent\textbf{Limitations.}
Explicit intelligence depends on state estimation, which does not yet fully cover arbitrary non-rigid objects or very fine manipulation.
For a state of the statechart that state estimation does not cover, the node contract allows a learned skill, distilled on-policy~\cite{ross2011reduction} in the twin with code-as-policy as a teacher; we have not evaluated learned skills in this paper.
We will keep working toward explicit robotics.

\end{document}